\documentclass[accepted, specialissue]{melba}

\usepackage{amsmath,amsfonts}
\usepackage{formatfig}
\usepackage[normalem]{ulem}
\useunder{\uline}{\ul}{}
\usepackage{array}
\usepackage{multirow}
\usepackage[ruled]{algorithm2e}

\DeclareMathOperator*{\argmax}{argmax}

\melbaid{2026:059}  
\doi{10.59275/j.melba.2026-84cc}
\melbaauthors{Vatsala Sharma and Suyash P. Awate}  
\email{vatsala@cse.iitb.ac.in}
\volume{2026}
\firstpageno{1070}  
\melbayear{2026}  
\datesubmitted{2025-10-24}  
\datepublished{2026-12-11}  

\melbaspecialissue{IPMI 2025 special issue}
\melbaspecialissueeditors{Ipek Oguz, Shireen Elhabian, Ismail Ben Ayed}

\ShortHeadings {Bayesian Variational Deep Learning with Stochastic Perturbations and Langevin EM for Unsupervised Image-Quality Enhancement} {Vatsala Sharma and Suyash P. Awate}

\title{Bayesian Variational Deep Learning with Stochastic Perturbations and Langevin Expectation Maximization for Unsupervised Image-Quality Enhancement}

\author{
	\firstname Vatsala \surname Sharma \aff{1} \orcid{0000-0003-3751-944X},
	\name Suyash P. \surname Awate \aff{1} \orcid{0000-0002-4945-9539}
}
\affiliations{
	\num 1 \addr Computer Science and Engineering Department, Indian Institute of Technology (IIT) Bombay, Mumbai, India 400076 \\
}

\abstract{
	{\em Unsupervised} learning of deep neural networks (DNNs) for image-quality enhancement can overcome real-world challenges related to the dearth of high-quality training images in many clinical applications.
	Typical DNNs for weakly-supervised/unsupervised image restoration make strong assumptions that are often infeasible or undesirable in clinical scenarios, e.g., they (a)~demand multiple acquired degraded instances per scene,
	(b)~simulate degraded instances using simplistic degradation models, e.g., assuming independent identically-distributed noise per pixel/voxel, (c)~demand pre-training large diffusion models on large sets of high-quality images, or (d)~ignore estimating uncertainty in their outputs.
	We propose a brand-new {\em Bayesian} DNN learning framework for unsupervised image-quality enhancement incorporating
	(i)~{\em variational}/distribution
	modeling in latent space,
    (ii)~a novel Monte-Carlo {\em expectation maximization} of DNN parameters using {\em Langevin sampling} in latent space,
    (iii)~a novel statistical framework for {\em low-density sampling} to produce stochastic perturbations at multiple stages within the DNN architecture, for regularization and data-driven automatic generation of realistic degraded instances, and
    (iv)~a novel modified Langevin sampler for practically stable low-density sampling.
    We leverage our Bayesian learning framework for unsupervised image-quality enhancement of images exhibiting spatially-correlated degradations; specifically, for improving the quality of (reconstructed) images resulting from lower doses in X-ray computed tomography, lower doses in positron-emission tomography, and undersampling and noise in magnetic resonance imaging.
	Results on multiple publicly available datasets demonstrate the benefits of our DNN framework, over several existing methods, on in-distribution and out-of-distribution images. }


\begin{document}

\twocolumn[\maketitle]

\section{Introduction}
\label{sec:intro}
	\enluminure{D}{eep} neural network (DNN) learning for image-quality enhancement can play a vital role in many applications in medical imaging and image analysis where there is a natural dearth of high-quality training images. Such applications include reducing radiation doses in X-ray computed tomography (CT) and positron emission tomography (PET), speeding up acquisition in magnetic resonance imaging (MRI), improving the performance of subsequent processing methods (e.g., segmentation or classification), etc.
	However, typical DNN methods use supervised learning that needs paired training sets, with low-quality and high-quality image counterparts, which are expensive, time-consuming, or infeasible to acquire in many clinical scenarios. Thus, we focus on {\em unsupervised} learning with DNNs.
	
	The recent literature presents several methods on weakly-supervised, unsupervised, or zero-shot image-quality enhancement. However, such methods make strong {\em assumptions} about the characteristics of training images and their degradations, which either (i)~become {\em invalid} in clinical imaging scenarios~\citep{Lehtinen2018,Pang2021,Quan2022,Wang2023ICLR}, or (ii)~remain limited to one specific medical imaging modality~\citep{Yuan2020, Huang2025, Liu2025Med}.
	For example, some methods demand multiple acquired degraded instances per scene~\citep{Lehtinen2018,Sharma2022,Sharma2024Icip} or simulate noisy instances assuming independent identically-distributed (i.i.d.) noise per pixel/voxel~\citep{Pang2021,Quan2022}.
	Zero-shot methods~\citep{Ulyanov2018}, unlike learning-based methods, fail to leverage any information from a training set (high or low quality).
	A recent class of methods~\citep{Wang2023ICLR, Liu2025Med} are often (mis)referred to as zero-shot despite relying on pre-training large diffusion models using a large set of high-quality images; also, their training set is often in a non-medical domain with little resemblance to medical images.

	All aforementioned classes of methods ignore uncertainty estimation in their outputs, when such uncertainty can be vital in high-stake medical scenarios to human experts or subsequent image-processing methods~\citep{Zou2023,Lambert2024}. Variational learning has the ability to estimate uncertainty associated with the DNN outputs.
    Variational learning, widely used in Variational Auto-Encoders (VAEs)~\citep{vae}, has also been adapted to image restoration tasks in recent years. However, these methods rely on high-quality images either through (i)~supervised training~\citep{Yue2019, Soh2022, Yue2024}, or through (ii)~training with unpaired low-quality and high-quality data~\citep{Zheng2023, Wu2024}.    
	
	Learned DNN models often face severe challenges in generalizing to out-of-distribution (OOD) data~\citep{WhatOODis}, and sometimes even in-distribution (ID) data.
	DNN model learning (for training-based methods) or model fitting (for zero-shot methods) leverages many regularization schemes to reliably estimate the underlying regressors, e.g., priors on DNN parameters, stochasticity in optimization using batch subsets and algorithms like stochastic gradient descent (SGD)~\citep{SGD} and Adam~\citep{Adam}, dropout~\citep{dropout}, etc.
	In the same vein, we propose stochastic perturbations at multiple DNN layers, within a novel Bayesian learning framework, for improved DNN regularization.
    
	This paper makes many contributions.
	We propose a novel {\em Bayesian} DNN-learning formulation for unsupervised image quality enhancement that includes (i)~{\em stochastic perturbations} at multiple stages within the DNN architecture, for regularization as well as data-driven automatic generation of realistic degraded instances, and (ii)~{\em variational}/distribution modeling in latent space that also allows uncertainty estimation for enhanced images.
	To sample stochastic perturbations, we propose a novel statistical framework for {\em low-density sampling}, including a novel {\em modified Langevin} scheme to enable stability during sampling in practice.
	Given the sampled perturbations, to optimize DNN parameters, we propose a novel Monte-Carlo {\em expectation maximization} (EM) that subsumes variational modeling in latent space and uses Langevin sampling during learning~\citep{langevin}.
    Results on multiple publicly available datasets demonstrate the benefits of our DNN framework, over several existing methods, on ID and OOD images.

\section{Related Works}
\label{sec:related}

To overcome the unavailability/dearth of high-quality images, a class of methods relies on training sets comprising {\em multiple acquired instances} of low-quality/degraded images per scene.
Noise2Noise (N2N)~\citep{Lehtinen2018} is a {\em weakly-supervised} method for image denoising, assuming i.i.d. noise, which trains using multiple independently acquired noisy images of the same scene. N2N showed that just by relying on the natural regularization properties of DNNs, even without high-quality data, DNNs can learn to denoise nearly as effectively as fully-supervised methods. However, the need for multiple acquisitions per scene hampers N2N's applicability in medical imaging.
ssDEM~\citep{Sharma2022,Sharma2024Media} uses semi-supervised learning for image quality enhancement of low-dose PET-CT, but, like N2N, relies on multiple acquisitions per scene (unlike typical clinical protocols).
Unlike N2N and ssDEM that need multiple acquired noisy images per scene, our framework utilizes a single low-quality acquired image per scene (in its training set) and then automatically generates (distributions of) degraded images using stochastic data-driven perturbations within a Bayesian learning framework.

Another class of methods relies on {\em unsupervised} learning by {\em simulating multiple lower-quality instances} of each low-quality image in the provided training set.
Recorrupted-to-recorrupted (R2R)~\citep{Pang2021} extends N2N to cases when multiple acquisitions, for the same scene, are unavailable; given a single noisy image, R2R simulates a pair of degraded images for use during training by recorrupting them, adhocly, by introducing i.i.d. zero-mean additive Gaussian noise.
UNID~\citep{Quan2022} further extends R2R to non-blind deconvolution, which can be used for deblurring and super-resolution when given an appropriate degradation kernel.
Half2Half (H2H)~\citep{Yuan2020}, designed for unsupervised enhancement of low-dose CT images, where, for each degraded image in the training data, H2H simulates two separate instances of images corresponding to half of the dose of the degraded image in the training set.
In similar spirit, the method Randomly Self-Supervised learning via Data Undersampling (RSSDU)~\citep{Huang2025}, designed for unsupervised enhancement of undersampled MRI, performs further random undersampling in the k-space, to generate two separate versions of each original training image for learning their DNN.
Unlike R2R and UNID that simulate two recorrupted images by introducing (adhocly) i.i.d. Gaussian noise, and unlike H2H and RSSDU that are designed for a specific imaging modality and are inapplicable to other modalities, our framework can adapt to the varying spatially-correlated degradations observed across multiple imaging modalities (CT, MRI, PET), through the use of data-driven stochastic perturbations at multiple stages within the DNN architecture.

Noise2Void (N2V)~\citep{Krull2019} proposes {\em unsupervised} denoising relying on blind-spot {\em masking}, to mask out a random set of pixels in the DNN input, and then using these masked pixels at the output end to define the DNN loss. This allows each pixel value to be predicted using only its neighborhood pixel values, allowing for effective denoising for spatially uncorrelated noise. However, the assumption of uncorrelated noise may not hold true in medical applications involving image reconstructions from low-quality/dose or subsampled data.
A modified-N2V scheme~\citep{Song2021} for PET images uses group-level pre-training followed by individual fine-tuning (which increases run time) during inference. However, it additionally uses anatomical MRI images from PET-MRI, and in case of unavailability of this additional information, the performance of this method is likely to suffer.
Unlike N2N, R2R, UNID, ssDEM, N2V, and modified-N2V, our proposed method models data-driven stochastic perturbations to model the effects of spatially uncorrelated as well as correlated degradations in input images; we generate these perturbations using a novel Langevin sampling scheme within a Bayesian learning framework.

Another class of DNN methods, aiming to overcome the paucity of large high-quality training sets, relies on {\em zero-shot} learning, pioneered by deep image prior (DIP)~\citep{Ulyanov2018}.
DIP is an unsupervised method for image restoration devoid of any training stage, but relies on DNN-model fitting during inference itself. This method relies solely on the regularization properties of the underlying DNN and some knowledge about the degradation model for image quality enhancement. In a similar vein, \cite{Quan2025CVPR} propose a zero-shot method that relies on blind-spot masking similar to N2V, but relies on an implicit neural representation to resample noisy pixels, effectively reducing correlated noise while preserving the essential pixel correlations.
Other zero-shot methods have been proposed for super-resolution/deconvolution tasks for medical 	images~\citep{Chen2023ICCV,Sample2024,Remedios2024}.
While zero-shot learning eliminates a training stage, thereby also eliminating the need for any training data, it comes with several drawbacks compared to training-based methods that use fully-supervised/weakly-supervised/unsupervised learning, e.g., (i)~risk of model overfitting, (ii)~challenging hyperparameter tuning stemming from the absence of a validation dataset, (iii)~very long inference times resulting from iterative algorithms (at test time) involving multiple passes through the DNN, etc.

Some recent methods rely on large pre-trained DNN models such as {\em diffusion 	models}~\citep{Chung2022,Wang2023ICLR,Li2023,He2024,Liu2025Med} and transformers~\citep{Korkmaz2022TMI}, and
sometimes (mis)refer to themselves as ``zero-shot'' methods. Unlike earlier zero-shot methods, e.g., DIP, these methods typically rely on prior models that have been trained using supervised learning on large high-quality image sets. Pre-training such large diffusion/transformer models can itself be challenging in the medical domain with limited availability of high-quality data. Moreover, directly using a prior trained on a non-medical image dataset or a medical dataset with different imaging characteristics (such as variations arising from different scanners, dose-levels etc.) can lead to comparatively poor performance for the medical dataset at hand (as our results empirically demonstrate).

Variational learning in VAEs~\citep{vae} is mathematically unsuitable for image-to-image translation problems where the DNN input and output are different by design. 
Other methods using variational learning combined with full supervision have been employed for various image quality enhancement tasks such as blind denoising~\citep{Yue2019}, blind image super-resolution~\citep{Yue2024}, JPEG compression artifacts reduction~\citep{Soh2022}, etc.
Another set of methods, to overcome the challenges associated with collecting paired datasets, rely on unpaired sets of low-quality and high-quality data. For instance, \cite{Zheng2023} use variational learning to first learn a image-degradation model and then use the learned degradation model to synthesize paired training data for the downstream supervised models; they apply their method to tasks like denoising, super-resolution, and low-light image enhancement.
Variational Translator (VaT)~\citep{Wu2024} uses variational learning to form a bridge between pre-trained image restoration models and pre-trained models for high-level vision tasks in order to improve their performance. 
Unlike these methods, our variational learning framework performs end-to-end learning for image quality enhancement without any pre-trained models or any high-quality data.

This paper is a significant extension over our preliminary work~\citep{Sharma2025Ipmi}. This paper presents (i)~a more comprehensive discussion of the related works, in Section~\ref{sec:related}, (ii)~our theoretical framework underlying the EM learning scheme with more rigorous detail, in Section~\ref{sec:theta}, (iii)~a more statistically-motivated interpretation of our notion of low-density sampling for generating stochastic perturbations, in Section~\ref{sec:ABC}, (iv)~an algorithmic summary of the overall training process, in Section~\ref{sec:alg}, (v)~an analysis and comparison of the training and inference times for the proposed method and various existing methods, in Section~\ref{sec:time}, (vi)~a comparative analysis of different Langevin sampling algorithms within our learning framework, in Section~\ref{sec:sampling}, and (vii)~a detailed exploration of the role of stochastic perturbations in the learning and their variations across different imaging modalities, in Section~\ref{sec:perturb}.

\section{Methods}

\begin{figure*}[!t]
  \oneWidth[1] {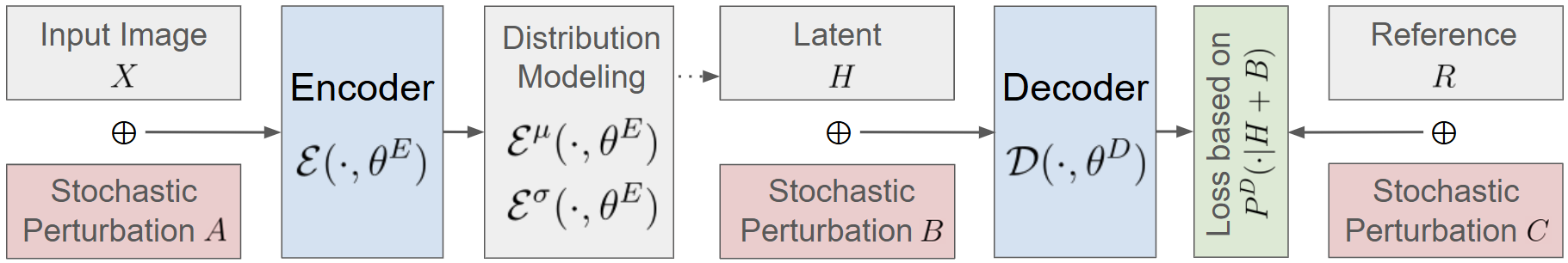}
  \caption
  {
    {\bf Bayesian Learning with Stochastic Perturbations and Langevin EM.}
    We model {\em distributions} on the stochastic perturbations $(A,B,C)$ and the latent representation $H$,
    within a novel joint generative model $P (X,R, H, A,B,C, \theta)$.
    We propose sampling $(A,B,C)$ from {\em low-density} regions using normalized Langevin diffusion, and
    maximum-a-posteriori estimation of $\theta$ using Monte-Carlo EM with Langevin sampling of $H$.
    Variational modeling on $H$ leads to uncertainty estimates for decoder outputs.
  }
  \label{fig:method}
\end{figure*}

We propose a DNN framework for unsupervised image quality enhancement (Figure~\ref{fig:method}), with Bayesian
statistical modeling incorporating (i)~variational or distribution modeling in latent space, (ii)~stochastic
perturbations for regularization at multiple stages within the DNN architecture, (iii)~novel low-density
sampling for perturbations using normalized Langevin diffusion, and (iv)~novel EM optimization of DNN
parameters using Langevin sampling in latent space. We refer to our Langevin EM framework coupled with stochastic perturbations as {\bf pLEM}.

\begin{figure}[!b]
	\oneWidth[0.39] {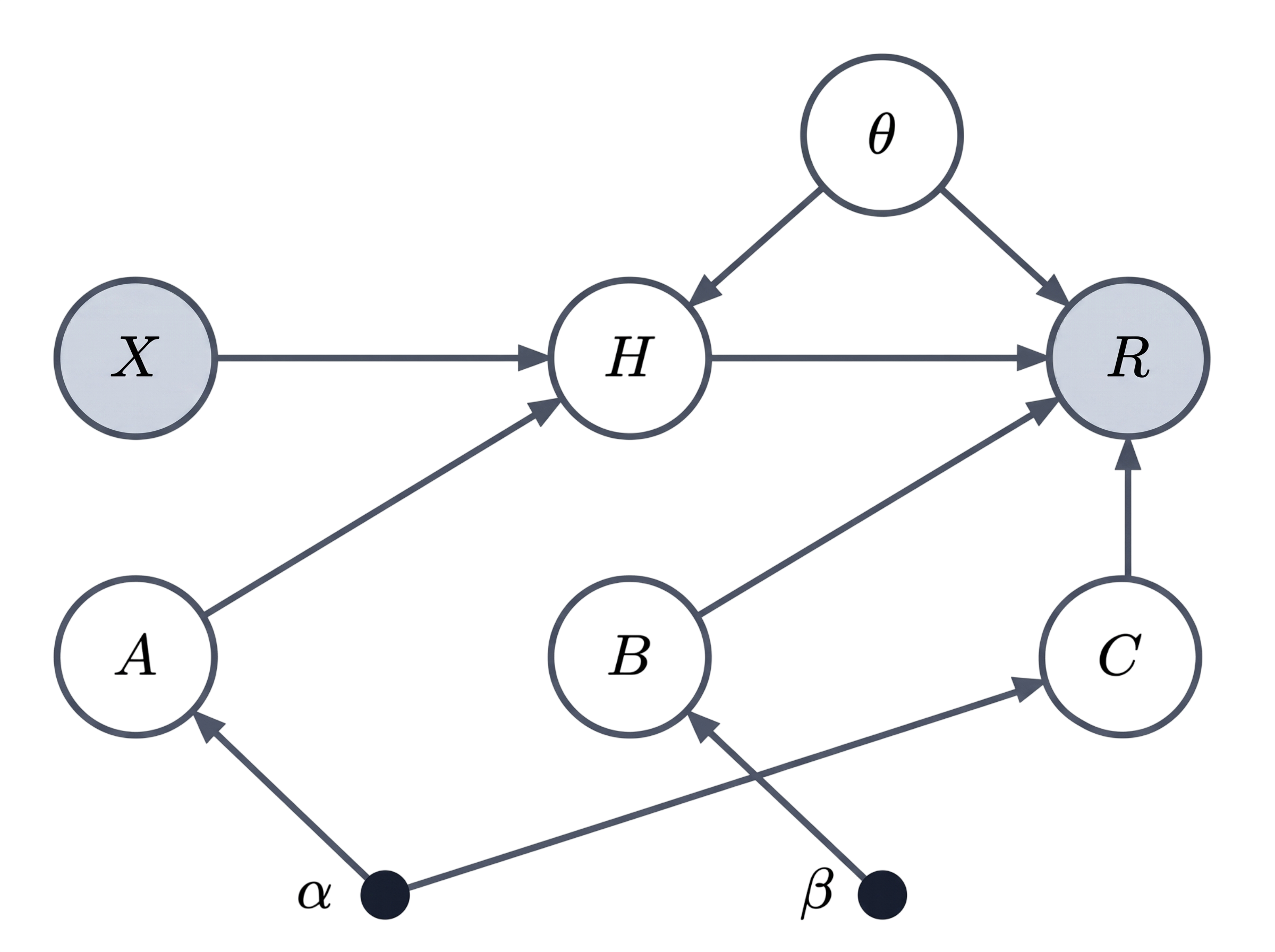}
	\caption
	{
		\revision{
		{\bf Dependency graph for generative model.}
		Latent variable $H$ depends on the encoder inputs, image $X$ and perturbation $A$, as well as network parameters $\theta$. Reference $R$ depends on the decoder inputs, $H$ and perturbation $B$, as well as perturbation $C$ and network parameters $\theta$. Perturbations $(A, C)$ and $B$ depend on tunable hyper-parameters $\alpha$ and $\beta$ respectively.
	}}
	\label{fig:graph}
\end{figure}

\subsection{Background: MCMC and Langevin Sampling}

We are proposing a probabilistic solution for image quality enhancement, where distribution modeling over the latent space and the stochastic perturbations forms a vital part of the deep learning framework. These DNN informed distributions are complex and very high dimensional. Generating accurate samples from them for the purpose of DNN learning can be achieved through Markov chain Monte Carlo (MCMC) algorithms, that are employed to sample from analytically intractable distributions. There are various MCMC algorithms that can theoretically be applied to our method (further discussion on this is Section~\ref{sec:mala}), but we select the Langevin sampling algorithm~\citep{mala} for its straightforward implementation \revision{and lower computational cost in comparison to the previous EM-based deep learning methods~\citep{Sharma2022, Sharma2024Media} that rely on the Metropolis-Hastings sampling algorithm.}
	
Langevin sampling is a MCMC procedure that allows sampling of variable $N$ from a distribution $P(N)$ using only the function $\nabla_N \log P(N)$. Initializing the first sample $n^0$ from an arbitrary prior distribution, it iteratively generates subsequent samples \revision{(for iterations $l=1,\ldots,L$)} as
\begin{flalign}
	n^{l+1} \leftarrow n^l + \epsilon \nabla_N \log P(N) + \sqrt{2\epsilon}z^l
\end{flalign}
where $\epsilon>0$ is the step size for scaling the gradient magnitude and $z^l \sim \text{Normal}(0,1)$. The term $\sqrt{2\epsilon}z^l$ introduces noise/stochasticity to the sampling procedure. When $\epsilon \rightarrow 0$ and $L \rightarrow \infty$, the sample $n^L$ converges to a sample from $P(N)$ under some regulatory conditions. With a sufficiently small $\epsilon$ and a sufficiently large $L$, in practice, the errors in sampling are considered negligible. This stochastic gradient based sampling scheme fits into our training framework very well (detailed discussion in Sections~\ref{sec:H} and \ref{sec:ABC}).

\subsection{Bayesian Modeling}
\label{sec:model}

Let $X$ be the {\em degraded} image (observed) that is input to the DNN for image quality enhancement, with an
associated probability density function (PDF) $P (X)$.
Associated with $X$, let $Y$ be the corresponding {\em high-quality} image (unknown/unobserved), and
let $R$ be the corresponding {\em reference} image (observed) used to compute the loss with respect to the DNN
output.
In typical supervised learning, $R = Y$ (observed) and the DNN directly learns a mapping from $X$ to
$Y$. However, in weakly/self-supervised scenarios, $R$ can be a lower-quality image or some variant of $X$
itself; some such methods model $R$ as another degraded image that is either acquired, e.g., in
N2N~\citep{Lehtinen2018}, or simulated, e.g., in R2R~\citep{Pang2021}, where $X$ and $R$ are assumed to be
independently degraded versions of $Y$. Such weakly/self-supervised methods rely on the principle that DNN models behave like regularizers in their own right and hence serve as a vital tool in cases where $Y$ is unavailable and the next available alternative, i.e., $R$ is used for loss computation.

For {\em variational} modeling, let $H$ represent the {\em hidden} or {\em latent} random
variable/representation associated with $X$. Image quality enhancement is an ill-posed inverse problem, and
the distribution of $H$ also implicitly represents the distribution/uncertainty associated with the estimated
enhanced image.

For {\em regularized Bayesian learning}, we propose to inject data-driven {\em stochastic perturbations}~\citep{PerturbOptStatBook,PerturbMAP} during DNN learning at three different stages within
the DNN architecture.
Let $A$, $B$, and $C$ model independent zero-mean additive perturbations associated with $X$, $H$, and $R$, respectively, with {\em prior} PDFs $P (A; \alpha)$, $P (B; \beta)$, and $P (C; \alpha)$ parameterized by $\alpha$ and $\beta$. The role of the random perturbations $(A,B,C)$ is similar, in spirit, to the use of dropout~\citep{dropout} or stochasticity in optimization (e.g., in SGD~\citep{SGD} or Adam~\citep{Adam}) which also infuse random fluctuations in DNN layers and parameter estimates. Better regularization can improve generalization of the DNN for both ID and OOD images. The role of stochastic perturbations $A,B,C$ can additionally be interpreted as aiding in simulating multiple degraded versions of the original input $X$ in a data-driven manner during training itself (akin to other weakly/unsupervised methods).

We propose an encoder-decoder DNN as follows.
The {\em encoder} $\mathcal{E}(\cdot; \theta^E)$, parameterized by $\theta^E$, maps the perturbed input image $X+A$ to a PDF $P (H | X,A)$ for the latent variable $H$.
We model the latent PDF $P (H | X, A)$ as a factored Gaussian with (i)~an encoder-mapped mean vector $\mathcal{E}^\mu(\cdot; \theta^E)$ and (ii)~an  encoder-mapped vector $\mathcal{E}^\sigma(\cdot; \theta^E)$ representing $\sqrt{2}$ times the standard deviations; we represent this PDF as $G^E (H; \mathcal{E}^\mu(X+A; \theta^E), \mathcal{E}^\sigma(X+A; \theta^E)/\sqrt{2})$.
The {\em decoder} $\mathcal{D}(\cdot; \theta^D)$, parameterized by $\theta^D$, models a PDF on high-quality images $Y$ as follows. The input $H$ to the decoder is perturbed by $B$, and the PDF output of the decoder is perturbed by $C$. Thus, we model $P (Y | H,B,C)$ as an isotropic Gaussian with (i)~mean $\mathcal{D} (H+B; \theta^D) - C$ and (ii)~standard deviation $1/\sqrt{2}$.
In the absence of observed high-quality images $Y$, i.e., within a weakly/self-supervised learning regime, DNN training would (as described later) evaluate the decoder output PDF $P (\cdot | H,B,C)$ at the reference image $R$, i.e., $P (R | H,B,C)$. We represent this PDF as $G^D (R; \mathcal{D}(H+B; \theta^D) - C, 1/\sqrt{2})$. This Gaussian PDF model on $R$ is equivalent to using a Gaussian PDF model $G^D (R+C; \mathcal{D}(H+B; \theta^D), 1/\sqrt{2})$ on $R+C$.
Let $\theta := \theta^E \cup \theta^D$ model all DNN parameters, with the standard isotropic-Gaussian prior
$P (\theta)$ leading to the squared-norm regularization penalty.
We design the joint PDF, and the underlying generative model, in accordance with the dependency relationship graph in Figure~\ref{fig:graph} which is informed by the input/output relationships depicted in Figure~\ref{fig:method}, as
\begin{flalign}
  \label{eq:joint}
  P (X,H,R,&A,B,C, \theta; \alpha,\beta):=
  \nonumber \\
  &
  P (X) P (\theta) P (A; \alpha)
  P (H | X,A; \theta)
  \nonumber \\
  &
  P (B; \beta) P (C; \alpha)
  P (R | H,B,C; \theta).
\end{flalign}

\subsection{Learning Strategy}
\label{sec:learning}

Let $\mathcal{S}^{\text{XR}} := \{ (X_i,R_i) \}_{i=1}^I$ be the training sample set.
Associated with $(X_i,R_i)$, let $H_i$ be the latent/hidden variable, and let $(A_i,B_i,C_i)$ be the random perturbation variables.
We propose maximum-a-posteriori (MAP) estimation for $\theta$ as $\argmax_\theta P (\theta | \mathcal{S}^{\text{XR}}) = \argmax_\theta P (\theta, \mathcal{S}^{\text{XR}})$, where $P (\theta, \mathcal{S}^{\text{XR}})$
integrates out the latent variables $H_i$ and the perturbation variables $(A_i,B_i,C_i)$ from the joint PDFs $P (X_i, H_i, R_i, A_i, B_i, C_i, \theta; \alpha,\beta)$, as follows.
We integrate out the latent variables $H_i$ using Monte-Carlo sampling for each $H_i$, which would tend to produce more samples from the high-density regions of the joint PDF.
We integrate out the perturbations $(A_i,B_i,C_i)$ using Monte-Carlo sampling from the {\em low-density} regions of the joint PDF; our notion of low-density sampling is described later in Section~\ref{sec:ABC}.

We propose an iterative learning strategy that alternately performs the following two steps:
(i)~given sample sets of the triplets $(A_i,B_i,C_i)$, we propose EM to update $\theta$
(Section:~\ref{sec:theta}) while sampling each latent variable $H_i$ using Langevin diffusion (Section:~\ref{sec:H}), and
(ii)~given $\theta$ and the sample sets for $H_i$, we propose to sample each triplet $(A_i,B_i,C_i)$ using
Langevin diffusion with normalized gradient vectors (Section:~\ref{sec:ABC}).

\subsection{EM-based Optimization for DNN Parameters}
\label{sec:theta}

Given a sample set $\mathcal{S}^{\text{ABC}} := \{ \{ (A_{ij},B_{ij},C_{ij}) \}_{j=1}^J \}_{i=1}^I$, we
propose to update $\theta$ to maximize the posterior distribution $P (\theta | \mathcal{S}^{\text{XR}}, \mathcal{S}^{\text{ABC}})$ that has integrated out latent variables $H_i$ from the joint PDF as
\begin{flalign}
\int_{H_1,\cdots,H_I} P (\theta, H_1,\cdots,H_I | \mathcal{S}^{\text{XR}}, \mathcal{S}^{\text{ABC}}) dH_1
\cdots dH_I.
\end{flalign}
We propose EM optimization to solve this problem elegantly.
At iteration $t$ of the EM algorithm, with parameter estimates $\theta^t$, the E step designs a tight lower bound of the log-posterior PDF $\log P (\theta |  \mathcal{S}^{\text{XR}}, \mathcal{S}^{\text{ABC}})$ as the sum of (i)~the expectation of the {\em complete-data} log-posterior over the posterior PDF of the hidden variable, i.e., the function $Q (\theta; \theta^t, \mathcal{S}^{\text{XR}}, \mathcal{S}^{\text{ABC}})$, and (ii)~an entropy-based term independent of $\theta$. Subsequently, the M step maximizes/increases the lower bound through an update of $\theta$. The function $Q (\theta; \theta^t,\mathcal{S}^{\text{XR}}, \mathcal{S}^{\text{ABC}})$ is
\begin{flalign}
	\label{eq:Q}
	&Q (\theta; \theta^t, \mathcal{S}^{\text{XR}}, \mathcal{S}^{\text{ABC}}) :=
	\nonumber \\
	&E_{P ( H_1,\cdots,H_I | \mathcal{S}^{\text{XR}}, \mathcal{S}^{\text{ABC}}, \theta^t)}
	[
	\log P (\theta, H_1,\cdots,H_I | \mathcal{S}^{\text{XR}}, \mathcal{S}^{\text{ABC}})
	].
\end{flalign}
We propose Monte Carlo expectation using a sample set $\mathcal{S}^H :=$ $\{ \{ H_{ik} \}_{k=1}^K \}_{i=1}^I$
	where each $H_{ik}$ is drawn independently from the posterior PDF
	$P (H_i | \mathcal{S}^{\text{XR}}, \mathcal{S}^{\text{ABC}}, \theta^t)$ (described later in Section~\ref{sec:H}).
	Then, the Monte-Carlo estimate of the $Q (\theta; \theta^t, \mathcal{S}^{\text{XR}}, \mathcal{S}^{\text{ABC}})$ function, is
	\begin{flalign}
		\label{eq:QHtheta}
		& \widehat Q (\theta,\mathcal{S}^{\text{H}}; \theta^t, \mathcal{S}^{\text{XR}}, \mathcal{S}^{\text{ABC}})
        \nonumber \\
		&= \frac{1}{K}
		\sum_{i=1}^I
		\sum_{k=1}^K
		\log P (\theta,H_{ik}|\mathcal{S}^{\text{XR}}, \mathcal{S}^{\text{ABC}}) \\
		&=\frac{1}{K}
		\sum_{i=1}^I
		\sum_{j=1}^J
		\sum_{k=1}^K
		\log P (\theta,H_{ik}|X_i,R_i,A_{ij},B_{ij},C_{ij}) \\
		&=IJ \log P(\theta) \nonumber \\
		&+\frac{1}{K}
		\sum_{i=1}^I
		\sum_{j=1}^J
		\sum_{k=1}^K
		\log P (H_{ik}|X_i,R_i,A_{ij},B_{ij},C_{ij},\theta).
	\end{flalign}
	The posterior distribution for the latent variable $H_{ik}$, denoted by $P (H_{ik}|X_i,R_i,A_{ij},B_{ij},C_{ij},\theta)$, can be modified to obtain
	\begin{flalign}
		& \widehat Q (\theta,\mathcal{S}^{\text{H}} ; \theta^t,\mathcal{S}^{\text{XR}},\mathcal{S}^{\text{ABC}})
        \nonumber \\
		& = IJ \log P (\theta)
		\nonumber \\
		&+ \frac{1}{K}
		\sum_{i=1}^I
        \sum_{j=1}^J
		\sum_{k=1}^K
		\log P(H_{ik},R_i|\theta,X_i,A_{ij},B_{ij},C_{ij})
		\nonumber \\
		&- \frac{1}{K}
		\sum_{i=1}^I
        \sum_{j=1}^J
		\sum_{k=1}^K
		\log P(R_i|\theta,X_i,A_{ij},B_{ij},C_{ij}),
	\end{flalign}
	where the conditional PDFs in the last term are independent of $\theta$ and $A_{ij},B_{ij},C_{ij}$, and hence can be ignored during the optimization in the M step. Considering the joint model described in Equation~\ref{eq:joint}, $\widehat Q (\theta,\mathcal{S}^{\text{H}}; \theta^t,\mathcal{S}^{\text{XR}},\mathcal{S}^{\text{ABC}})$ can be further simplified as
	\begin{flalign}
		& \widehat Q (\theta,\mathcal{S}^{\text{H}}; \theta^t, \mathcal{S}^{\text{XR}},\mathcal{S}^{\text{ABC}}) 
        \nonumber \\
		&= IJ \log P (\theta^E) + IJ \log P (\theta^D)
		\nonumber \\
		&+ \frac{1}{K}
		\sum_{i=1}^I
		\sum_{j=1}^J
		\sum_{k=1}^K
		\log P(H_{ik}|X_i,A_{ij};\theta^E)
		\nonumber \\
		&+ \frac{1}{K}
		\sum_{i=1}^I
        \sum_{j=1}^J
		\sum_{k=1}^K
		\log P(R_i|H_{ik},B_{ij},C_{ij};\theta^D),
	\end{flalign}
	Replacing the probability terms with the appropriate Gaussian PDFs, we obtain
	\begin{flalign}
		&\widehat Q (\theta,\mathcal{S}^{\text{H}}; \theta^t,\mathcal{S}^{\text{XR}},\mathcal{S}^{\text{ABC}}) \nonumber \\
		&= IJ \log P (\theta^E) + IJ \log P (\theta^D)
		\nonumber \\
		&+ \frac{1}{K}
		\sum_{i=1}^I
        \sum_{j=1}^J
		\sum_{k=1}^K
		\log G^E\bigg(H_{ik};\mathcal{E}^\mu(X_i+A_{ij};\theta^E), 
        \nonumber \\
        &\hspace{135pt}
        \frac{\mathcal{E}^\sigma(X_i + A_{ij}; \theta^E)}{\sqrt{2}}\bigg)
		\nonumber \\
		&+ \frac{1}{K}
		\sum_{i=1}^I
        \sum_{j=1}^J
		\sum_{k=1}^K
		\log G^D\bigg(R_i+C_{ij};\mathcal{D}(H_{ik}+B_{ij}; \theta^D),
        \nonumber \\
        &\hspace{160pt}
        \frac{1}{\sqrt{2}}\bigg),
	\end{flalign}
	Hence, the $\widehat Q (\theta,\mathcal{S}^{\text{H}}; \theta^t,\mathcal{S}^{\text{XR}},\mathcal{S}^{\text{ABC}})$ function, independent of any constant additive terms, can be expressed as
	\begin{flalign}
		\label{eq:QMC}
		&\widehat Q (\theta,\mathcal{S}^{\text{H}}; \theta^t,\mathcal{S}^{\text{XR}},\mathcal{S}^{\text{ABC}})
		\nonumber \\
		&= IJ \log P (\theta^E) + IJ \log P (\theta^D)
		\nonumber \\
		&- \sum_{i=1}^I
		\sum_{j=1}^J
        \sum_{n=1}^N
		\log ([\mathcal{E}^\sigma (X_i + A_{ij}; \theta^E)]_n)
		\nonumber \\
		&-
		\frac{1}{K}
		\sum_{i=1}^I
		\sum_{j=1}^J
		\sum_{k=1}^K
		\sum_{n=1}^N
		\bigg(
		\frac
		{[ H_{ik} - \mathcal{E}^\mu (X_i + A_{ij}; \theta^E)]_n }
		{ [\mathcal{E}^\sigma (X_i + A_{ij}; \theta^E)]_n }
		\bigg)^2
		\nonumber \\
		&-
		\frac{1}{K}
		\sum_{i=1}^I
		\sum_{j=1}^J
		\sum_{k=1}^K		
		\| R_i + C_{ij} - \mathcal{D} (H_{ik} + B_{ij};\theta^D) \|_{\text{F}}^2,
	\end{flalign}
	where the $[\cdot]_n$ operator denotes the $n$-th element of the underlying $N$-dimensional tensor, and $\| \cdot \|_{\text{F}}$ denotes the Frobenius norm of the underlying tensor.
		
	Given $\mathcal{S}^{\text{XR}}$, $\mathcal{S}^{\text{ABC}}$, and $\mathcal{S}^{\text{H}}$, the M step aims to update $\theta^t$ to $\theta^{t+1}$ such that $\widehat Q (\theta^{t+1}; \theta^t) \ge \widehat Q (\theta^t; \theta^t)$. We use iterative gradient based updates using Adam, which introduces stochasticity to avoid local maxima and also implicitly applies the
	squared-norm prior/regularization stemming from $\log P (\theta^E)$ and $\log P (\theta^D)$.

	\subsection{Latent Space Sampling}
	\label{sec:H}

	We obtain the sample set $\mathcal{S}^H := \{ \{ H_{ik} \}_{k=1}^K \}_{i=1}^I$ using Langevin diffusion that relies on the gradients (with respect to each latent variable $H_i$) of the {\em log}-posterior PDF for each latent variable $H_i$, i.e., $P (H_i | \mathcal{S}^{\text{XR}}, \mathcal{S}^{\text{ABC}}, \theta^t)$. 
    At the beginning of the training, i.e., at EM iteration $t = 0$, each $H_{ik}$ is initialized by independently sampling from a multivariate standard uniform distribution. For subsequent EM iterations, i.e., $t > 0$, each $H_{ik}$ retains its value from the previous EM iteration.
    Subsequently, Langevin diffusion sampling iteratively updates each $H_{ik}$ ($L$ times) as
	\begin{flalign}
		\label{eq:LangSampleH}
		H_{ik}
		\leftarrow
		H_{ik}
		&+
        \epsilon_H
		\nabla_{H_{ik}}
		\log P (H_{ik} | \mathcal{S}^{\text{XR}}, \mathcal{S}^{\text{ABC}}, \theta^t)
		  \nonumber \\
		&+
		\sqrt {2 \epsilon_H} Z_H 
		,
	\end{flalign}
	where $\epsilon_H > 0$ is the step-size, and
	$Z_H$ is a random vector drawn from the multivariate standard normal PDF.
	
	Now, consider the posterior 
	\begin{flalign}
	P (H_i | \mathcal{S}^{\text{XR}}, \mathcal{S}^{\text{ABC}}, \theta^t) =
	\frac{P (H_i, \theta^t | \mathcal{S}^{\text{XR}}, \mathcal{S}^{\text{ABC}})}
	{P (     \theta^t | \mathcal{S}^{\text{XR}}, \mathcal{S}^{\text{ABC}})}
	\end{flalign}
	where the denominator is independent of $H_i$, and therefore not needed for Langevin sampling.
	The desired gradient in Equation~\ref{eq:LangSampleH} equals the gradient of the complete-data log-posterior PDF $\log P (H_i, \theta^t | \mathcal{S}^{\text{XR}}, \mathcal{S}^{\text{ABC}})$, which equals the gradient of
	$\widehat Q (\theta, \mathcal{S}^{\text{H}}; \theta^t,\mathcal{S}^{\text{XR}},\mathcal{S}^{\text{ABC}})$ at $\theta = \theta^t$ (as per Equation~\ref{eq:QHtheta}). Hence, sampling for $H_i$ requires the gradient computation of only the $\widehat Q (\theta^t, \mathcal{S}^{\text{H}}; \theta^t,\mathcal{S}^{\text{XR}},\mathcal{S}^{\text{ABC}})$ function.

	This paper chooses $K := 1$ for computational efficiency and to infuse sampling-related stochasticity (unlike
	$K \rightarrow \infty$ that would remove Monte-Carlo-sampling related stochasticity), in the same vein as
	Adam/SGD and mini-batches introduce stochasticity that is beneficial for learning/optimization.

	\subsection{Low-Density Sampling of Perturbations}
	\label{sec:ABC}
	
	This section details our notion of ``low-density" sampling. In typical regimes for statistical sampling, a greater number of sample points tend to be obtained from the regions near the modes of the distribution. One could refer to this as ``high-density" sampling, i.e, sampling from regions of high probability density. The aim of the stochastic perturbations $A,B,C$ in pLEM's learning framework is to regularize the
	learning of the regressor underlying the DNN mapping that, in turn, leads to better generalization. We propose ``low-density" sampling for the perturbations, i.e, we aim to obtain a larger number of sampled perturbations from regions of low probability density.
	
	Given a sample set $\mathcal{S}^{\text{H}} := \{ \{ H_{ik} \}_{k=1}^K \}_{i=1}^I$ and an estimate for
	$\theta$, we propose to sample the perturbations $(A,B,C)$ to create the sample set $\mathcal{S}^{\text{ABC}}$ from the low-density regions of their posterior PDF $P (A,B,C | X,H,R, \theta)$. For this purpose, we propose a Gibbs sampling scheme that iteratively samples the perturbation variables from their conditional distributions (i.e., $P(A|B,C, X,H,R, \theta)$, $P(B|A,C, X,H,R, \theta)$, $P(C|A,B, X,H,R, \theta)$), where each conditioning uses the previously sampled values of the conditioned variables.
    
\begin{figure}[t!]
		\oneWidthLabel {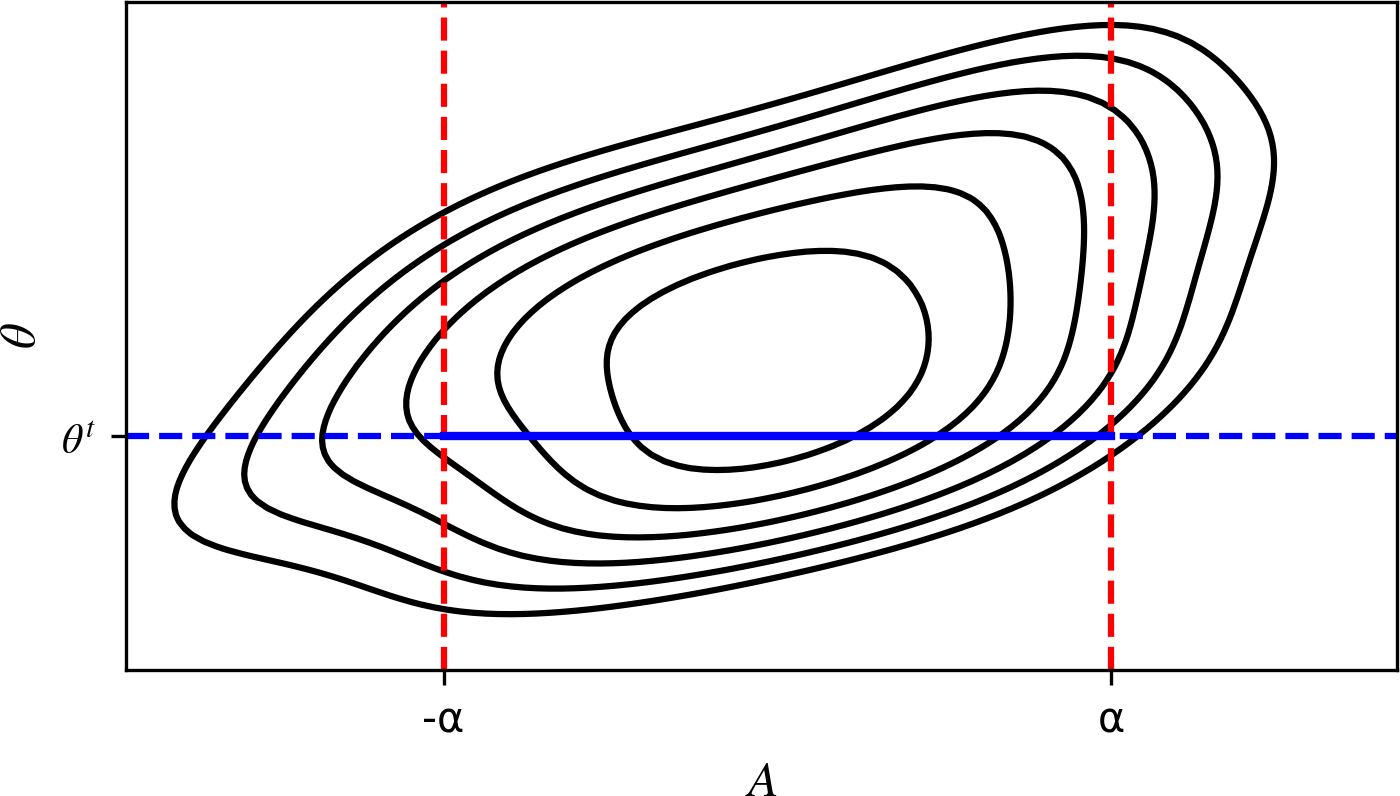}{(a) The joint PDF $P(A,\theta|B,C,X,H,R)$ with constraints (in red) on $A$ in accordance to the prior $P(A;\alpha)$. The blue line represents the fixed value of $\theta=\theta^t$ at the current iteration.}{1}
		\oneWidthLabel {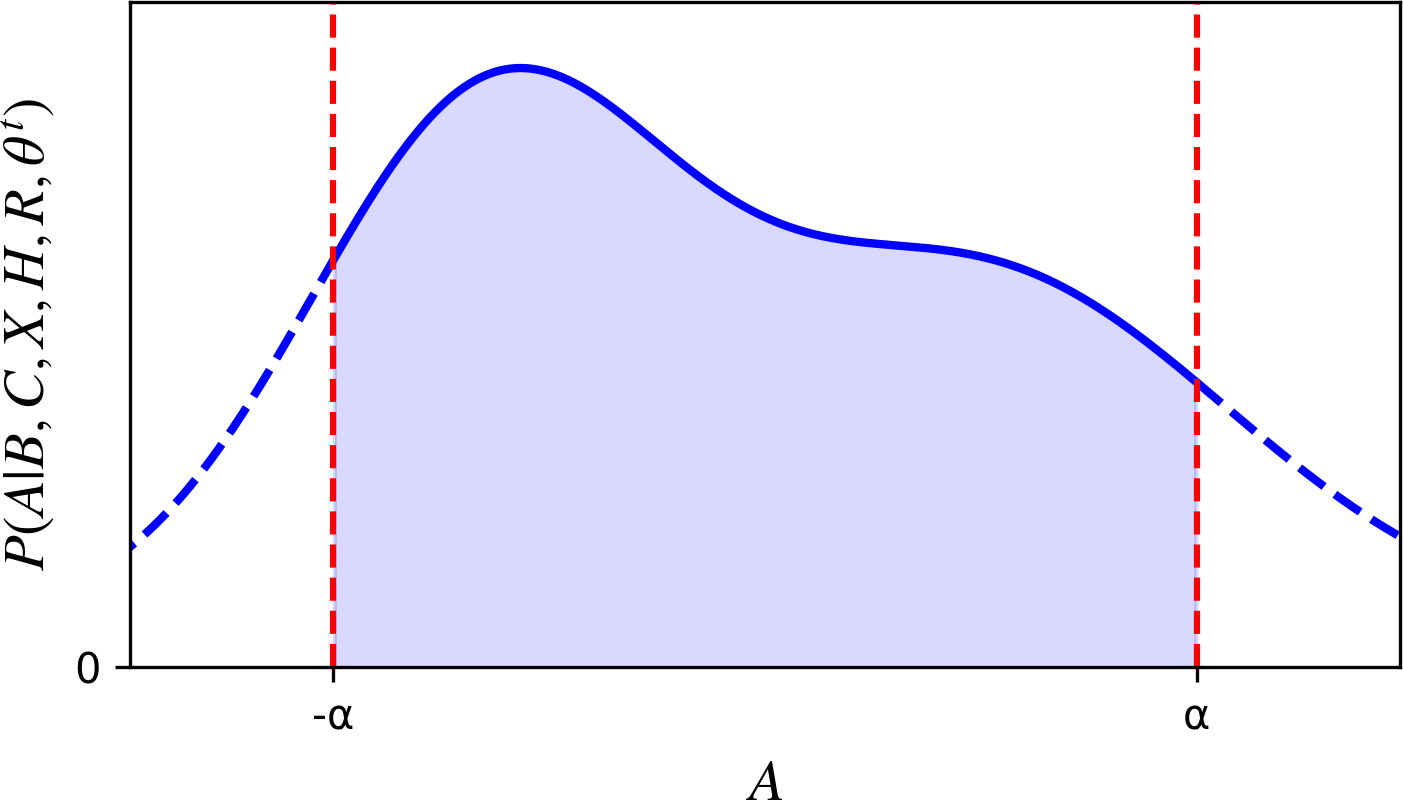}{(b) At $\theta=\theta^t$, the posterior $P(A|B,C,X,H,R,\theta^t)$ with constraints on $A$. We wish to sample from low-density regions of the shaded area.}{1}
		\oneWidthLabel {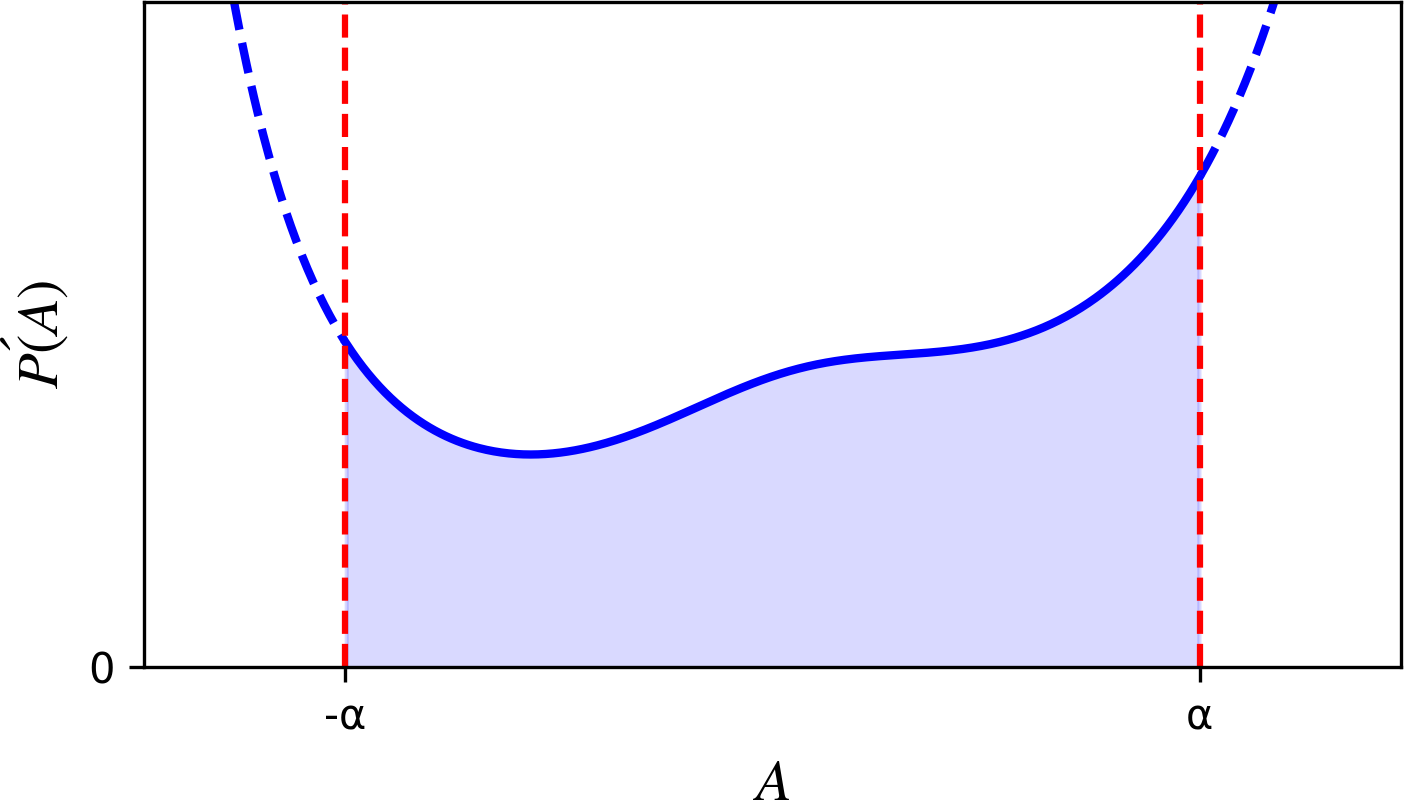}{(c) The PDF $P'(A)$ designed to facilitate low-density sampling for $A$ from its posterior. }{1}
		\caption
		{
			{\bf Low-density sampling for perturbations} $A$ from its posterior is similar to standard sampling from $P'(A)$.
		}
		\label{fig:prob}
	\end{figure}

	Consider the sampling of $A$ from the low-density regions of its posterior $P(A|B,C, X,H,R,\theta)$. At a particular iteration $t$ of the training process, let Figure~\ref{fig:prob} (a) represent the joint posterior distribution over $A$ and $\theta$, $P(A,\theta|B,C,X,H,R)$. For any values of $A$ and $\theta$, the joint posterior is computed by marginalizing out the latent variable $H$. In the alternating optimization scheme followed for updating $\theta$ and perturbations (including $A$), let the last update for $\theta$ set its value at $\theta^t$ (shown in blue in Figure~\ref{fig:prob}(a)). Let the prior $P(A;\alpha)$ define a finite support for the feasible set of $A$. In our current experiments, $P(A;\alpha) = \text{Uniform} (-\alpha,\alpha)$. Other examples of priors could be uniform  distributions over regions defined by an upper limit on the $p$-norm/quasinorm of $A$, i.e., $\|A\|_p \leq \alpha$, where $p > 0$ and $\alpha > 0$; our chosen case stems from using the infinity norm. The current limits on $A$ are shown in red in Figure~\ref{fig:prob}(a).

	Figure~\ref{fig:prob}(b) represents the posterior for $A$ with fixed $\theta=\theta^t$, i.e., $P(A|B,C,X,H, R,\theta^t)$. We wish to sample $A$ from the low-density regions of this PDF within the defined limits (area shaded in blue). Under the assumption that within the limits $[-\alpha,\alpha]$, $0<P(A|B,C,X,H, R,\theta^t)<\infty$, we define the distribution 
	\begin{flalign}
		P'(A) := \frac{1} {\mathcal{Z}}
        \frac{1} {P(A|B,C,X,H,R,\theta^t)},
	\end{flalign}
	where $\mathcal{Z}$ represents the normalizing factor defined over the interval $[-\alpha,\alpha]$. $P'(A)$ is visualized in Figure~\ref{fig:prob}(c). It can be clearly observed that sampling from the low-density regions of $P(A|B,C,X,H, R,\theta^t)$ is similar to standard (high-density) sampling from $P'(A)$, under the constraints enforced by the prior $P(A;\alpha)$. 
	For sampling from $P'(A)$, Langevin diffusion relies on the gradients, with respect to $A$, of $\log P'(A)$, i.e.,
	\begin{flalign}
    \label{eq:NegativeGrad}
		\nabla_{A} \log P'(A)
		=- \nabla_{A} \log P(A|B,C,X,H, R,\theta^t).
	\end{flalign} 
	
	In this way, we propose to perform low-density sampling for perturbations $A_i$, as well as $B_i$ and $C_i$, by reducing the task to Langevin sampling that employs the {\em negative} gradients of the log-posterior PDF $\log P (A_i,B_i,C_i | \mathcal{S}^{\text{XR}}, \mathcal{S}^{\text{H}}, \theta)$.
	Langevin diffusion for sampling relies on the gradients (with respect to each $A_i,B_i,C_i$), where
	\begin{flalign}
		P (A_i,B_i,C_i  | \mathcal{S}^{\text{XR}}, \mathcal{S}^{\text{H}}, \theta) =
		\frac{
		P (A_i,B_i,C_i ,
		\mathcal{S}^{\text{XR}}, \mathcal{S}^{\text{H}}, \theta)}{P (\mathcal{S}^{\text{XR}}, \mathcal{S}^{\text{H}},
		\theta)}
        ,
	\end{flalign} 
	where the denominator is independent of $(A_i,B_i,C_i)$.
	Thus, the desired gradients equal the gradients of the log-joint PDF
	$\log P (A_i,B_i,C_i , \mathcal{S}^{\text{XR}}, \mathcal{S}^{\text{H}}, \theta)$. Now,
	\begin{flalign}
		& \log P (A_i,B_i,C_i , \mathcal{S}^{\text{XR}}, \mathcal{S}^{\text{H}}, \theta)
		\nonumber \\
		&= \log P (\theta , \mathcal{S}^{\text{XR}}, \mathcal{S}^{\text{H}}|A_i,B_i,C_i ) + \log  P (A_i,B_i,C_i )
		\nonumber \\
		&= \log P (\theta | \mathcal{S}^{\text{XR}}, \mathcal{S}^{\text{H}},A_i,B_i,C_i ) + \log P(\mathcal{S}^{\text{XR}}, \mathcal{S}^{\text{H}})
		\nonumber \\
		&+ \log  P (A_i,B_i,C_i )
		\label{eq:grad_abc}
	\end{flalign}
	Here, the gradient (with respect to $A_i,B_i,C_i$) of the first term  can be computed using the $\widehat Q (\theta, \mathcal{S}^{\text{H}}; \theta^t, \mathcal{S}^{\text{XR}}, \mathcal{S}^{\text{ABC}})$ function (as discussed below), the second term is independent of ($A_i,B_i,C_i$), and the gradient of the third term can be computed using the priors defined on $A_i,B_i,C_i$.
	
	Consider the gradient of $\log P (\theta | \mathcal{S}^{\text{XR}}, \mathcal{S}^{\text{H}},A_i,B_i,C_i)$, the first term in Equation~\ref{eq:grad_abc}. EM designs a tight lower-bound to the log-posterior PDF $\log P (\theta | \mathcal{S}^{\text{XR}}, \mathcal{S}^{\text{ABC}})$ as the sum of the $Q (\theta)$ function and entropy terms that are independent of $\theta$. While the entropy terms do not impact the gradient with respect to $\theta$ (hence, ignored in EM, e.g., in Section~\ref{sec:theta}), these terms are dependent on $\mathcal{S}^{\text{ABC}}$. In addition, the Monte Carlo approximation of $Q (\theta)$, i.e., $\widehat Q (\theta, \mathcal{S}^{\text{H}}; \theta^t,\mathcal{S}^{\text{XR}},\mathcal{S}^\text{ABC})$ relies on the sample set $\mathcal{S}^{\text{H}}$ that is obtained for a certain fixed value of $\mathcal{S}^{\text{ABC}}$. For the sake of computational tractability, we propose to ignore the effects of the dependence of (i)~the entropy terms and (ii)~sample set $\mathcal{S}^{\text{H}}$  on $A_i,B_i,C_i$, because these effects are minor and get dominated by the high stochasticity in the small-sized sampled set $\mathcal{S}^{\text{H}}$. Thus, we propose to compute the gradient of $\log P (\theta | \mathcal{S}^{\text{XR}}, \mathcal{S}^{\text{H}},A_i,B_i,C_i)$ as the gradient of $\widehat Q (\theta, \mathcal{S}^{\text{H}}; \theta^t, \mathcal{S}^{\text{XR}}, \mathcal{S}^{\text{ABC}})$. Indeed, in practice, our results show that the algorithm performs well despite ignoring these effects. 
	
    For the sampling of $\mathcal{S}^{\text{ABC}}$, we propose to use a variant of Langevin diffusion sampling, that we refer to as \textit{projected-and-normalized-gradient} Langevin diffusion sampling. At the beginning of the training, i.e., at EM iteration $t = 0$, each $A_{ij}, B_{ij}, C_{ij}$ is initialized by independently sampling from a multivariate uniform distribution over the range $[-\alpha,\alpha]$ for $A_{ij}$ and $C_{ij}$, and over the range $[-\beta,\beta]$ for $B_{ij}$. For subsequent EM iterations, i.e., $t > 0$, each $A_{ij}, B_{ij}, C_{ij}$ retains its value from the previous EM iteration.
    The first step for the updates is gradient computation, performed as
	\begin{flalign}
		A_{ij}'
		\leftarrow&
		- \sum_{n=1}^N
		\nabla_{A_{ij}}
		\bigg( 
		\log[\mathcal{E}^\sigma (X_i + A_{ij}; \theta^E)]_n
		\bigg)
		\nonumber \\
		&-
		\frac{1}{K}
		\sum_{k=1}^K
		\sum_{n=1}^N
		\nabla_{A_{ij}}
		\bigg( 
		\frac
		{ [H_{ik} - \mathcal{E}^\mu (X_i + A_{ij}; \theta^E) ]_n}
		{ [\mathcal{E}^\sigma (X_i + A_{ij}; \theta^E)]_n }
		\bigg)^2
		\nonumber \\
		&+ \nabla_{A_{ij}} \log P (A_{ij}; \alpha)
		\label{eq:LangSampleABCA}
		,
        \\
		B_{ij}'
		\leftarrow&
		-\frac{1}{K}
		\sum_{k=1}^K
		\nabla_{B_{ij}} ( 
		\| R_i + C_{ij} - \mathcal{D} (H_{ik} + B_{ij};\theta^D) \|_{\text{F}}^2)
		\nonumber \\
		&+ \nabla_{B_{ij}} \log P (B_{ij}; \beta)
		\label{eq:LangSampleABCB}
		, \text{ and}
        \\
		C_{ij}'
		\leftarrow&
		-\frac{1}{K}
		\sum_{k=1}^K
		\nabla_{C_{ij}} (
		\| R_i + C_{ij} - \mathcal{D} (H_{ik} + C_{ij};\theta^D) \|_{\text{F}}^2)
		\nonumber \\
		&+ \nabla_{C_{ij}} \log P (C_{ij}; \alpha)
		\label{eq:LangSampleABCC}
        .
	\end{flalign}

    Unlike standard Langevin sampling, here we rescale the step-size by the Frobenius norm of the gradient of the log-PDF. This helps stabilize the gradient computation in low-PDF regions where the log-PDF gradient is equivalent to the ratio of the PDF gradient to the PDF value; if the PDF value tends to zero, then, even small non-zero PDF-gradient vectors can lead to instability in the ratios. The initial step sizes are set as $\epsilon_A^0 > 0$, $\epsilon_B^0 > 0$, and $\epsilon_C^0 > 0$ for $A,B,C$ respectively. Before each Langevin sampling update, the initial step sizes are rescaled using the norm of the gradients. However, to ensure the convergence of the Langevin sampling algorithm, the step size is required to be $\ll 1$. The step sizes are hence updated as
    
	\begin{flalign}
		\epsilon_{A}
		\leftarrow&
		\max \bigg( \frac {\epsilon_{A}^0 }{\| A_{ij}' \|_{\text{F}}} , \epsilon_{A}^0 \bigg)
		\label{eq:normalizeEpsA}
		,
		\\ 
		\epsilon_{B}
		\leftarrow&
		\max \bigg( \frac {\epsilon_{B}^0 }{\| B_{ij}' \|_{\text{F}}} , \epsilon_{B}^0 \bigg)
		\label{eq:normalizeEpsB}
		, \text { and}
		\\ 
		\epsilon_{C}
		\leftarrow&
		\max \bigg( \frac {\epsilon_{C}^0 }{\| C_{ij}' \|_{\text{F}}} , \epsilon_{C}^0 \bigg)
		\label{eq:normalizeEpsC}
		.
	\end{flalign}
    Subsequently, our {\em normalized-gradient} Langevin diffusion sampling then iteratively updates he perturbations ($L$ times) using the new step size as
	\begin{flalign}
		A_{ij}
		\leftarrow&
		A_{ij}
		-
		\epsilon_A
		A_{ij}'
        +
		\sqrt {2 \epsilon_A} Z_A, 
		\label{eq:LangSampleABC2A}
		\\
		B_{ij}
		\leftarrow&
		B_{ij}
		-
		\epsilon_B
		B_{ij}'
        +
		\sqrt {2 \epsilon_B} Z_B, \text{ and}
		\label{eq:LangSampleABC2B}
		\\
		C_{ij}
		\leftarrow&
		C_{ij}
		-
		\epsilon_C
		C_{ij}'
        +
		\sqrt {2 \epsilon_C} Z_C
        .
		\label{eq:LangSampleABC2C}
	\end{flalign}
	where $Z_A$, $Z_B$, $Z_C$ are random vectors drawn from the multivariate standard normal PDF.
	Note that the updates are along the negative gradient (in accordance with Equation~\ref{eq:NegativeGrad}).

	This paper chooses the priors $P (A, \alpha)$, $P (B, \beta)$, and $P (C, \alpha)$ as per-component uniform 	distributions over the ranges $[-\alpha,\alpha]$ and $[-\beta,\beta]$. In that case, (i)~the gradients of their log-prior terms become zero, (ii)~the support of $(A_{ij}, B_{ij}, C_{ij})$ becomes restricted over their specific ranges, and (iii)~we apply projections on $(A_{ij}, B_{ij}, C_{ij})$ following their Langevin updates as 
    \begin{flalign}
		A_{ij}
		\leftarrow &\min (\alpha, \max (-\alpha, A_{ij})),
		\label{eq:LangSampleProjectA}
		\\
		B_{ij}
		\leftarrow &\min (\beta, \max (-\beta, B_{ij})), \text{ and}
		\label{eq:LangSampleProjectB}
		\\
		C_{ij}
		\leftarrow &\min (\alpha, \max (-\alpha, C_{ij})).
		\label{eq:LangSampleProjectC}
	\end{flalign}
    
    This leads to {\em projected-and-normalized-gradient} Langevin diffusion sampling, designed specifically for low-density sampling of perturbations $A,B,C$. 
	This paper chooses $J := 1$ for computational efficiency and for retaining Monte-Carlo-sampling related stochasticity ($J \rightarrow \infty$ would remove such stochasticity), in the same spirit as Adam, the notion of batch subsets, and the sampling of the latent vectors $H_i$ introduce stochasticity that is beneficial for the learning process.

\begin{algorithm}[!t]
	
  \KwIn {Training dataset $\mathcal{S}^\text{XR}$.}
  
  \nl Initialize $\mathcal{S}^\text{H}, \mathcal{S}^\text{ABC}, \theta$ randomly.
  
  \nl \While{convergence not reached}
  {
    
    \nl \For{each mini-batch $\mathcal{S}^\text{XR}_\text{mini}$ in $\mathcal{S}^\text{XR}$}
    {
      \tcc{E-step: Latent space and low-density perturbation sampling}
      \nl \label{alg-ln:sampling} \For{each $H_{ik} \in \mathcal{S}^\text{H}_\text{mini}$}
      {
        \nl \For{$l = 1$ \KwTo $L$}
        {
          \nl $H_{ik} \leftarrow H_{ik} + \epsilon_H \nabla_{H_{ik}} \log P (H_{ik} | \mathcal{S}^{\text{XR}}_\text{mini}, \mathcal{S}^{\text{ABC}}_\text{mini}, \theta) + \sqrt {2 \epsilon_H} Z_H$ \tcp*{Eq.~\ref{eq:LangSampleH}}
        }
      }
      
      \nl \For{each $(A_{ij}, B_{ij}, C_{ij}) \in \mathcal{S}^\text{ABC}_\text{mini}$}
      {
        \nl \For{$l = 1$ \KwTo $L$}
        {
          \revision{
            \nl Compute $A'_{ij}, B'_{ij}, C'_{ij}$ \tcp*{Eqs.~\ref{eq:LangSampleABCA}, \ref{eq:LangSampleABCB}, \ref{eq:LangSampleABCC}}
            
            \nl Update step sizes $\epsilon_A,\epsilon_B,\epsilon_C$ \tcp*{Eqs.~\ref{eq:normalizeEpsA}, \ref{eq:normalizeEpsB}, \ref{eq:normalizeEpsC}
            }}
          
          \nl $A_{ij} \leftarrow \text{Proj}_{[-\alpha, \alpha]} \big( A_{ij} - \epsilon_A A_{ij}' + \sqrt{2 \epsilon_A} Z_A \big)$ \tcp*{Eqs.~\ref{eq:LangSampleABC2A}, \ref{eq:LangSampleProjectA}}
          
          \nl $B_{ij} \leftarrow \text{Proj}_{[-\beta, \beta]} \big( B_{ij} - \epsilon_B B_{ij}' + \sqrt{2 \epsilon_B} Z_B \big)$ \tcp*{Eqs.~\ref{eq:LangSampleABC2B}, \ref{eq:LangSampleProjectB}}
          
          \nl $C_{ij} \leftarrow \text{Proj}_{[-\alpha, \alpha]} \big( C_{ij} - \epsilon_C C_{ij}' + \sqrt{2 \epsilon_C} Z_C \big)$ \tcp*{Eqs.~\ref{eq:LangSampleABC2C}, \ref{eq:LangSampleProjectC}}
        }
      }
      
      \tcc{M-step: DNN parameter update to maximize objective function}
      \nl \label{alg-ln:theta} $\theta \leftarrow \text{Adam}\big(\theta, \nabla_{\theta}\widehat Q (\theta, \mathcal{S}^{\text{H}}_\text{mini}; \theta, \mathcal{S}^{\text{XR}}_\text{mini}, \mathcal{S}^\text{ABC}_\text{mini} )\big)$ \tcp*{Eq.~\ref{eq:QMC}}
    }
  }
  
  \KwOut {DNN parameters $\theta$.}
  
  \vspace{4pt}
  
  \caption{pLEM learning framework}
  \label{alg:plem}
\end{algorithm}

    \subsection{Algorithmic Summary}
    \label{sec:alg}
    
    The pLEM training algorithm, summarized in Algorithm~\ref{alg:plem}, starts by initializing the sample sets $\mathcal{S}^\text{H}$ and $\mathcal{S}^\text{ABC}$ and the DNN parameters $\theta$ randomly, as described earlier.
    In each subsequent training loop, we iterate over the training dataset $\mathcal{S}^\text{XR}$ through mini-batches denoted by $\mathcal{S}^\text{XR}_\text{mini}$.
    First, for each mini-batch, with fixed values for $\theta$, and the corresponding perturbation set $\mathcal{S}^\text{ABC}_\text{mini}$, we apply $L$ updates of the Langevin sampling algorithm, as described in Section~\ref{sec:H}, to the corresponding latent sample set $\mathcal{S}^\text{H}_\text{mini}$.

    Second, with fixed values for $\theta$, and the updated latent sample set $\mathcal{S}^\text{H}_\text{mini}$, we apply $L$ updates of the Langevin sampling algorithm,  as described in Section~\ref{sec:ABC}, to the corresponding perturbation sample set $\mathcal{S}^{\text{ABC}}_\text{mini}$. This sampling of the latent variable and perturbations during the forward pass over the DNN constitute the E-step of the EM algorithm.
    
    Third, with the fixed samples in $\mathcal{S}^\text{ABC}_\text{mini}$ and $\mathcal{S}^\text{H}_\text{mini}$, we update $\theta$ using the Adam optimizer to increase EM's objective function $\widehat Q (\theta, \mathcal{S}^{\text{H}}_\text{mini}; \theta, \mathcal{S}^{\text{XR}}_\text{mini}, \mathcal{S}^\text{ABC}_\text{mini} )$. This backward gradient propagation through the DNN constitutes the M-step of the EM algorithm.

\subsection{Architecture, Unsupervised Training, and Inference}
\label{sec:train}

Our learning framework can incorporate generic encoder-decoder architectures, with or without skip connections between the encoder and the decoder.
If skip connections are absent (e.g., in a VAE-like architecture), then the output of the bottleneck layer is the latent representation $H$.
If skip connections are present (e.g., in a UNet-like architecture), the combined outputs of all the encoder blocks forms our latent representation $H$.
This paper uses an encoder-decoder architecture with skip-connections, as used by N2N~\citep{Lehtinen2018}. 
For Langevin sampling, this paper sets the number of iterations as $L := 5$, and the step sizes as $\epsilon_H = \epsilon_A^0= \epsilon_B^0= \epsilon_C^0:= 0.001$. The mini-batch size is set to 1. The parameters $(\alpha, \beta)$ of the stochastic perturbations are free parameters that we tune using the validation set. \revision{The validation set contains low-quality, high-quality image pairs, and a validation loss is computed using Equation~\ref{eq:QMC} with the high-quality image as reference $R$ and the perturbations $A=B=C=0$. The use of high-quality data in the validation set entails that the overall trained model is influenced by a small amount of ground-truth data in an indirect manner. Regardless, the training process itself remains fully unsupervised. This validation approach is not unlike other unsupervised learning methods, especially those relying on zero-shot learning~\citep{Pang2021, Wang2023ICLR,Quan2025CVPR}. At a higher conceptual level, even in non-zero-shot methods or non-learning-based methods, there are aspects of the model/method that may be impossible to tune/design properly without some knowledge of ground-truth (high-quality) data, such as the network architecture, loss function, the inference/optimization scheme etc.}
	
In our unsupervised learning scenario, in the absence of an independently acquired reference image $R$, we set $R \leftarrow X$ such that the perturbed DNN input image $X+A$ and the perturbed reference image $R+C$ effective act as the two independently degraded versions of the underlying (unknown) high-quality image $Y$. This strategy improves over the N2N strategy that cannot perform without multiple independent medical image acquisitions of the same scene, and also improves over the R2R denoising strategy that adhocly (not data-driven) introduces simulated Gaussian perturbations to the input
image $X$. Moreover, the effect of our latent-space perturbation $B$ is akin to spatially correlated
perturbations in the input image $X$, which aim to mimic spatial correlations in real-world degradations
stemming from low-dose in CT/PET or subsampling in MRI.
Training uses the Adam optimizer with learning rate $1e-5$.
The total number of training iterations is not fixed, but is determined using the validation set and an early stopping criterion based on the objective function's value.

The inference scheme, for a test input $X'$, (i)~sets all perturbations $(A,B,C)$ to zero, (ii)~gets the quality-enhanced image as $\widehat Y := \mathcal{D} (\mathcal{E}^\mu (X'; \theta^E); \theta^D)$, and
(iii)~gets the uncertainty $\widehat U$ associated with $\widehat Y$ by sampling
$\{ H_s \sim P (H | X') \}_{s=1}^{100}$ from the encoder-modeled Gaussian in latent space, and computing the per-voxel standard deviation of the set of decoder mappings $\{ \mathcal{D} (H_s; \theta^D) \}_{s=1}^{100}$. The inference time required to obtain the quality enhanced image is at par with any state-of-the-art method as no sampling for perturbations is required. However, the inference time can increase if the uncertainty estimates are also needed.

\section{Results and Discussion}
\label{sec:results}
This section describes the datasets, the existing methods used in the comparative study, the qualitative and quantitative results for ID and OOD data, a comparative study of computational times for various methods, a comparative study for different MCMC sampling algorithms within pLEM and a detailed analysis of the role of the perturbations in pLEM learning.

\begin{table*}[!t]
	\centering
	\begin{tabular}{c!{\vrule width 1.2pt}ccc!{\vrule width 1.2pt}ccc!{\vrule width 1.2pt}ccc}
		Datasets $\rightarrow$
		& \multicolumn{3}{c!{\vrule width 1.2pt}}{CT (ID)}
		& \multicolumn{3}{c!{\vrule width 1.2pt}}{MRI (ID)}
		& \multicolumn{3}{c}{PET (ID)}
		\\ \hline
		Methods $\downarrow$ & \multicolumn{1}{c|}{SSIM$\uparrow$} & \multicolumn{1}{c|}{PSNR$\uparrow$}  & LPIPS$\downarrow$ & \multicolumn{1}{c|}{SSIM$\uparrow$} & \multicolumn{1}{c|}{PSNR$\uparrow$}  & LPIPS$\downarrow$ & \multicolumn{1}{c|}{SSIM$\uparrow$} & \multicolumn{1}{c|}{PSNR$\uparrow$}  & LPIPS$\downarrow$ \\ \hline
		N2N$^*$    & \multicolumn{1}{c|}{0.792}          & \multicolumn{1}{c|}{32.346}      & 0.136             & \multicolumn{1}{c|}{0.850}          & \multicolumn{1}{c|}{23.493}          & 0.523             & \multicolumn{1}{c|}{0.764}          & \multicolumn{1}{c|}{34.724}          & 0.043             \\
		N2V    & \multicolumn{1}{c|}{0.745}          & \multicolumn{1}{c|}{34.754}          & 0.125             & \multicolumn{1}{c|}{0.832}          & \multicolumn{1}{c|}{23.653}          & 0.352             & \multicolumn{1}{c|}{0.739}          & \multicolumn{1}{c|}{34.326}          & 0.042             \\
		DIP    & \multicolumn{1}{c|}{0.768}          & \multicolumn{1}{c|}{33.984}          & 0.138             & \multicolumn{1}{c|}{0.714}          & \multicolumn{1}{c|}{20.932}          & 0.683             & \multicolumn{1}{c|}{0.743}          & \multicolumn{1}{c|}{35.052}          & {\ul 0.026}       \\
		DDNM+  & \multicolumn{1}{c|}{0.832}          & \multicolumn{1}{c|}{32.495}          & 0.112             & \multicolumn{1}{c|}{0.851}          & \multicolumn{1}{c|}{{\ul 23.745}}    & {\ul 0.349}       & \multicolumn{1}{c|}{0.788}          & \multicolumn{1}{c|}{{\ul 36.100}}    & 0.027             \\
		R2R    & \multicolumn{1}{c|}{0.801}          & \multicolumn{1}{c|}{33.771}          & 0.105             & \multicolumn{1}{c|}{0.852}          & \multicolumn{1}{c|}{23.518}          & 0.523             & \multicolumn{1}{c|}{0.781}          & \multicolumn{1}{c|}{35.169}          & 0.037             \\
		ZS-BID & \multicolumn{1}{c|}{0.821}          & \multicolumn{1}{c|}{{\ul 35.723}}    & \textbf{0.102}    & \multicolumn{1}{c|}{0.850}          & \multicolumn{1}{c|}{23.741}          & 0.552             & \multicolumn{1}{c|}{0.738}          & \multicolumn{1}{c|}{34.856}          & 0.042             \\
		H2H    & \multicolumn{1}{c|}{\textbf{0.881}} & \multicolumn{1}{c|}{35.471}          & 0.108             & \multicolumn{3}{c!{\vrule width 1.2pt}}{N/A}                             & \multicolumn{3}{c}{N/A}                           \\
		DN-DP  & \multicolumn{1}{c|}{0.731}          & \multicolumn{1}{c|}{34.160}          & 0.117             & \multicolumn{3}{c!{\vrule width 1.2pt}}{N/A}                             & \multicolumn{3}{c}{N/A}                           \\
		pLEM:Ours  & \multicolumn{1}{c|}{\textbf{0.881}} & \multicolumn{1}{c|}{\textbf{35.948}} & {\ul 0.103}   & \multicolumn{1}{c|}{\textbf{0.868}} & \multicolumn{1}{c|}{\textbf{24.520}} & \textbf{0.321}    & \multicolumn{1}{c|}{\textbf{0.826}} & \multicolumn{1}{c|}{\textbf{36.255}} & \textbf{0.021}   \\
		pLEM--   & \multicolumn{1}{c|}{0.831}       & \multicolumn{1}{c|}{34.780}           & 0.113              & \multicolumn{1}{c|}{{\ul 0.853}}    & \multicolumn{1}{c|}{23.503}          & 0.489             & \multicolumn{1}{c|}{{\ul 0.790}}    & \multicolumn{1}{c|}{35.412}          & 0.032            
	\end{tabular}
	\newline
    \newline
    \newline
	\begin{tabular}{c!{\vrule width 1.2pt}ccc!{\vrule width 1.2pt}ccc!{\vrule width 1.2pt}ccc}
		Datasets $\rightarrow$
		& \multicolumn{3}{c!{\vrule width 1.2pt}}{CT (OOD)}
		& \multicolumn{3}{c!{\vrule width 1.2pt}}{MRI (OOD)}
		& \multicolumn{3}{c}{PET (OOD)}
		\\ \hline
		Methods $\downarrow$ & \multicolumn{1}{c|}{SSIM$\uparrow$} & \multicolumn{1}{c|}{PSNR$\uparrow$}  &
		LPIPS$\downarrow$ & \multicolumn{1}{c|}{SSIM$\uparrow$} & \multicolumn{1}{c|}{PSNR$\uparrow$}  & LPIPS$\downarrow$ & \multicolumn{1}{c|}{SSIM$\uparrow$} & \multicolumn{1}{c|}{PSNR$\uparrow$}  & LPIPS$\downarrow$ \\ \hline
		N2N$^*$& \multicolumn{1}{c|}{0.661}          & \multicolumn{1}{c|}{31.355}          & 0.180             & \multicolumn{1}{c|}{{\ul 0.834}}    & \multicolumn{1}{c|}{22.360}          & 0.554             & \multicolumn{1}{c|}{0.722}          & \multicolumn{1}{c|}{34.562}          & 0.047             \\
		N2V    & \multicolumn{1}{c|}{0.502}          & \multicolumn{1}{c|}{29.651}          & 0.200             & \multicolumn{1}{c|}{0.832}          & \multicolumn{1}{c|}{22.386}          & {\ul 0.404}       & \multicolumn{1}{c|}{0.698}          & \multicolumn{1}{c|}{33.774}          & 0.047             \\
		DIP    & \multicolumn{1}{c|}{0.679}          & \multicolumn{1}{c|}{31.336}          & 0.172             & \multicolumn{1}{c|}{0.701}          & \multicolumn{1}{c|}{20.215}          & 0.708             & \multicolumn{1}{c|}{0.691}          & \multicolumn{1}{c|}{33.993}          & {\ul 0.034}       \\
		DDNM+  & \multicolumn{1}{c|}{0.682}          & \multicolumn{1}{c|}{29.371}          & \textbf{0.145}    & \multicolumn{1}{c|}{0.822}          & \multicolumn{1}{c|}{21.864}          & 0.484             & \multicolumn{1}{c|}{0.719}          & \multicolumn{1}{c|}{{\ul 35.050}}    & 0.039             \\
		R2R    & \multicolumn{1}{c|}{0.723}          & \multicolumn{1}{c|}{33.258}          & 0.128             & \multicolumn{1}{c|}{0.833}          & \multicolumn{1}{c|}{22.376}          & 0.554             & \multicolumn{1}{c|}{0.734}          & \multicolumn{1}{c|}{34.913}          & 0.042             \\
		ZS-BID & \multicolumn{1}{c|}{0.705}          & \multicolumn{1}{c|}{32.974}          & 0.158             & \multicolumn{1}{c|}{0.830}          & \multicolumn{1}{c|}{{\ul 22.465}}    & 0.584             & \multicolumn{1}{c|}{0.732}          & \multicolumn{1}{c|}{33.965}          & 0.042            \\
		H2H    & \multicolumn{1}{c|}{\textbf{0.731}} & \multicolumn{1}{c|}{{\ul 33.587}}    & 0.157             & \multicolumn{3}{c!{\vrule width 1.2pt}}{N/A}                             & \multicolumn{3}{c}{N/A}                           \\
		DN-DP  & \multicolumn{1}{c|}{0.723}          & \multicolumn{1}{c|}{33.446}          & 0.165             & \multicolumn{3}{c!{\vrule width 1.2pt}}{N/A}                             & \multicolumn{3}{c}{N/A}                           \\
		pLEM:Ours & \multicolumn{1}{c|}{{\ul 0.726}} & \multicolumn{1}{c|}{\textbf{33.646}} & {\ul 0.156}       & \multicolumn{1}{c|}{\textbf{0.843}} & \multicolumn{1}{c|}{\textbf{23.075}} & \textbf{0.358}    & \multicolumn{1}{c|}{\textbf{0.775}} & \multicolumn{1}{c|}{\textbf{35.598}} & \textbf{0.027} \\
		pLEM--  & \multicolumn{1}{c|}{0.689}         & \multicolumn{1}{c|}{33.060}          & 0.162             & \multicolumn{1}{c|}{0.832}          & \multicolumn{1}{c|}{22.236}          & 0.523             & \multicolumn{1}{c|}{{\ul0.744}}     & \multicolumn{1}{c|}{35.045}          & 0.037
	\end{tabular}
	\vspace{1pt}
	\caption
	{
		{\bf Results: ID, OOD.}
		Values indicate means, of associated performance measures, across test sets.
		pLEM-- is the ablated version.
		Best-performing methods appear in bold; second-best-performing methods are underlined.
	}
	\label{table:ID_OOD}
\end{table*}

\subsection{Data}
We use three publicly available datasets for performance evaluation:
(i)~a {\em lung CT} dataset with 550 standard-dose images from the RIDER dataset~\citep{tcia,rider}, where we generate degraded reduced-dose images~\citep{Ding2018,Zeng2015} by introducing Gaussian-Poisson noise to scaled down
sinograms and finally applying a standard CT-reconstruction algorithm;
(ii)~a {\em brain PET} dataset with 10000 images from the Bern-Shanghai dataset~\citep{Xue2022}, which contains degraded reduced-dose images;
(iii)~a {\em knee MRI} dataset with 5600 high-quality images from the fastMRI~\citep{Knoll2020} dataset, where we generate realistic degraded images by Cartesian subsampling and Gaussian noise addition in k-space.
For all datasets, we use two disjoint sets of degraded images to represent ID and OOD data.

For CT data, (i)~ground-truth images correspond to a beam intensity of $10^6$, (ii)~the equivalent beam
intensity for images termed as ID is $5 \times 10^3$ (200$\times$ dose reduction), and (iii)~the equivalent
beam intensity for images termed as OOD is $10^3$ (1000$\times$ dose reduction).
For PET data, the standard dose images are the ground-truth, ID images have dose level 1/50, and OOD images have dose levels 1/100 and 1/20.
For MRI, ground-truth images use full sampling in k-space without any noise addition; ID and OOD images use,
respectively, 40\% and 35\% random-lines Cartesian sampling.
In all the three applications, the degraded images naturally exhibit spatially correlated noise stemming from
their standard image-reconstruction methods applied to transform-domain data.
We train separate models for each modality. We use the ID set for training, validation (hyperparameter tuning), and ID testing (70\%, 10\%, and 20\% split). We use OOD data solely for testing.

\subsection{ Methods}
We compare pLEM with 6 baselines: (i)~N2N$^*$~\citep{Lehtinen2018}, (ii)~N2V~\citep{Krull2019}, (iii)~DIP~\citep{Ulyanov2018}, (iv)~DDNM+~\citep{Wang2023ICLR} pre-trained on ImageNet, (v)~R2R~\citep{Pang2021}, (vi)~ZS-BID~\citep{Quan2025CVPR}. We additionally also compare pLEM against two CT-specific baselines, (i)~DN-DP~\citep{Liu2025Med}, that uses a diffusion model pre-trained on high-quality CT images to denoise low-dose CT in a zero-shot manner, and (ii)~H2H~\citep{Yuan2020}, that simulates paired training images with further reduced doses from the low-dose images in the training data.
N2N$^*$ is a modified unsupervised version of N2N~\citep{Lehtinen2018} that trains using a single degraded image instance per training sample instead of multiple degraded instances like N2N.
We create an {\em ablated} version of our framework devoid of any perturbations (i.e., $A,B,C=0$) that we call as {\em pLEM--}.
pLEM-- retains the \revision{variational modeling in the latent space (Section~\ref{sec:H}) and the MCEM based training strategy (Section~\ref{sec:theta}).} Further removing these two aspects of the pLEM-- framework would result in a standard U-Net model trained in an unsupervised manner. This is equivalent to the training approach for N2N$^*$.
All methods use the same training, validation and testing split. \revision{This entails that, for all methods, hyper parameter tuning utilizes the same validation set containing ground-truth data.}
Performance evaluation uses (i)~structural similarity index (SSIM), (ii)~peak-signal-to-noise ratio (PSNR), (iii)~learned perceptual image patch similarity (LPIPS)~\citep{Zhang2018}.

\begin{figure*}[!t]
	\fourAcrossLabelsWidth[0.75] {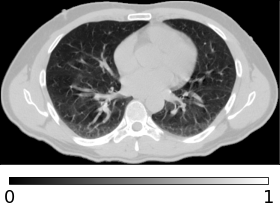} {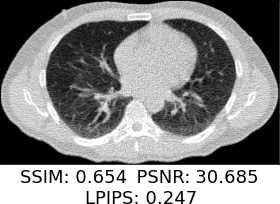} {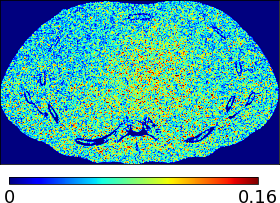} 	{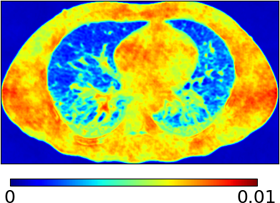} {Ground Truth} {Degraded Input} {Residual Magnitude (Input)} {Uncertainty Map: pLEM}
	\vspace{3pt}
	\fourAcrossLabelsWidth[0.75] {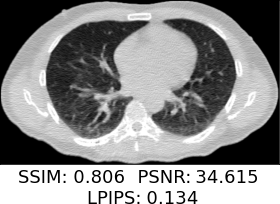} {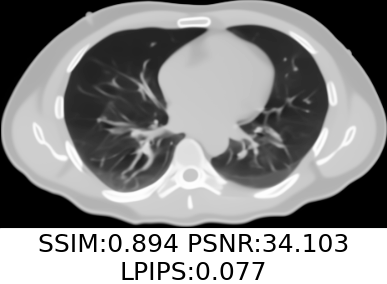} 	{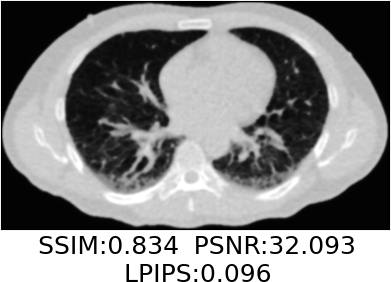} {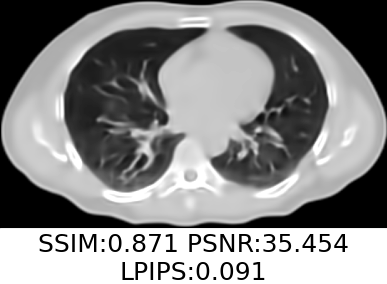} {N2V} {DDNM+} {R2R} {ZS-BID}
	\vspace{-2pt}
	\fourAcrossLabelsWidth[0.75] {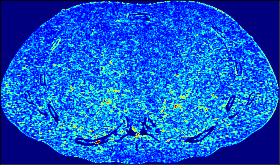} {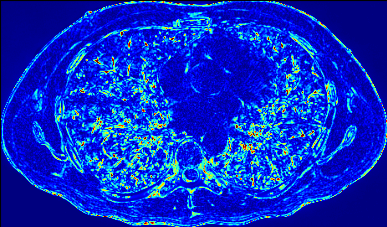} {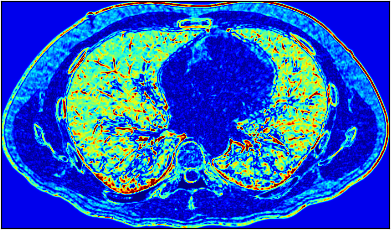} {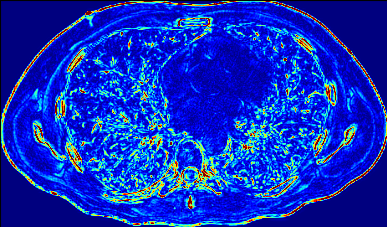} {Residual Mag. (N2V)} {Residual Mag. (DDNM+)} {Residual Mag. (R2R)} {Residual Mag. (ZS-BID)}
	\vspace{3pt}
	\fourAcrossLabelsWidth[0.75]{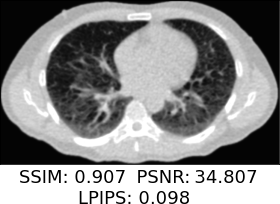} {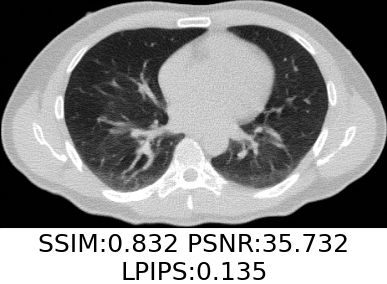} {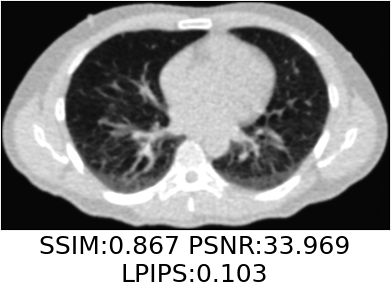} 	{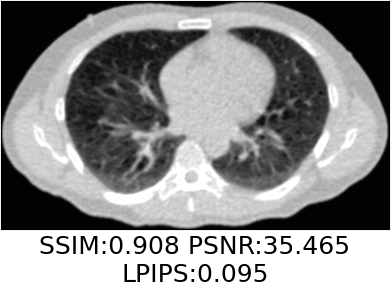} {H2H} {DN-DP} {pLEM--} {pLEM (Ours)}
	\vspace{-2pt}
	\fourAcrossLabelsWidth[0.75]{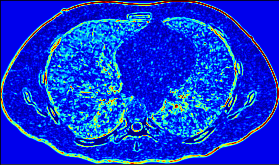} {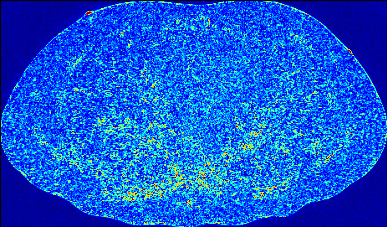} 	{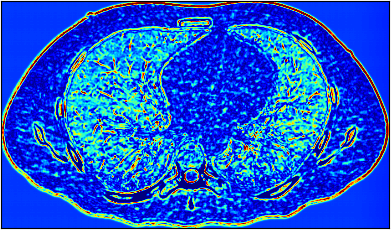} {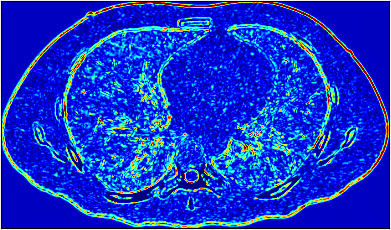} {Residual Mag. (H2H)} {Residual Mag. (DN-DP)} {Residual Mag. (pLEM--)} {Residual Mag. (pLEM)}
	\vspace{-9pt}
	\caption
	{	
		{\bf Results: Qualitative, CT}.
		Visualizing images (zoomed and cropped around subject's body) showing the ground truth, degraded test image, residual magnitude maps, DNN output images, and per-voxel uncertainty map from our method.
	}
	\label{fig:ct}
\end{figure*}

\begin{figure*}[!t]
	\fourAcrossLabelsWidth[0.58] {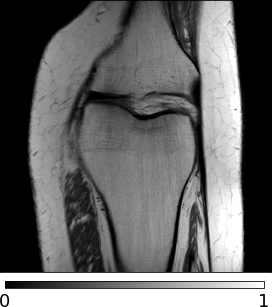} {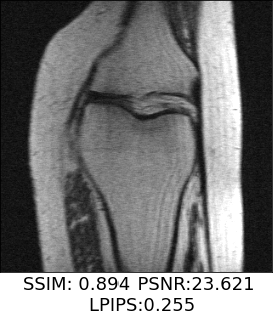}
	{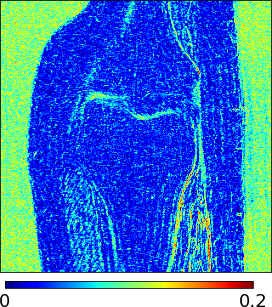} {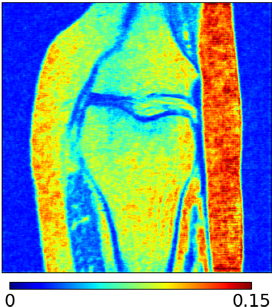} {Ground Truth} {Degraded Input} {Residual
		Magnitude (Input)} {Uncertainty Map: pLEM}
	\vspace{3pt}
	\fourAcrossLabelsWidth[0.58]{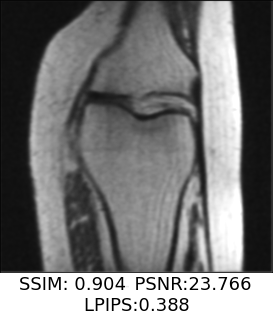} {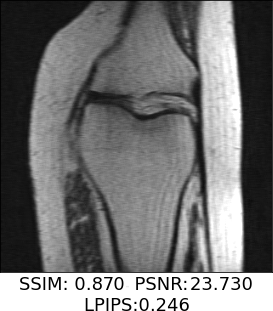}
	{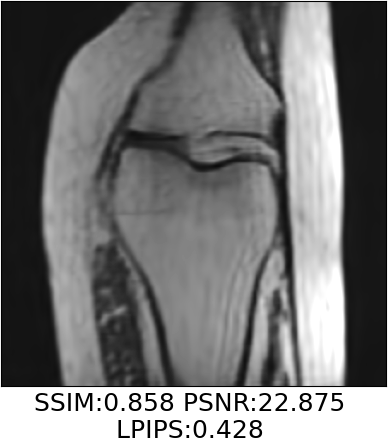}{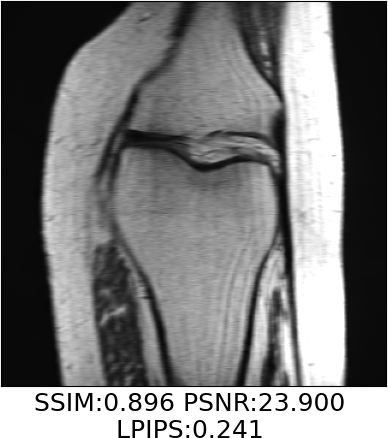} {N2N$^*$} {N2V} {DIP} {DDNM+}
	\vspace{-2pt}
	\fourAcrossLabelsWidth[0.59]{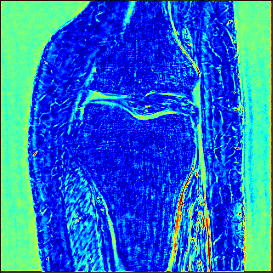} {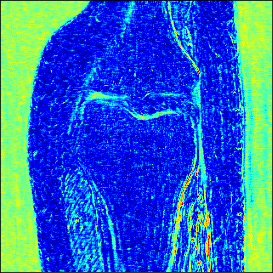}
	{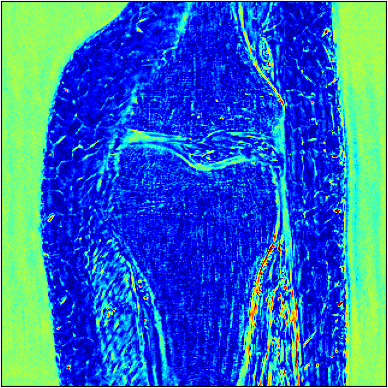}{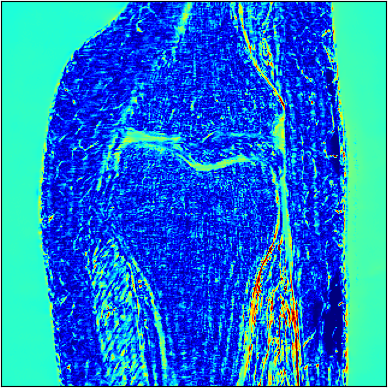} {Residual
		Mag. (N2N$^*$)} {Residual
		Mag. (N2V)} {Residual
		Mag. (DIP)} {Residual
		Mag. (DDNM+)}
	\vspace{3pt}
	\fourAcrossLabelsWidth[0.58]{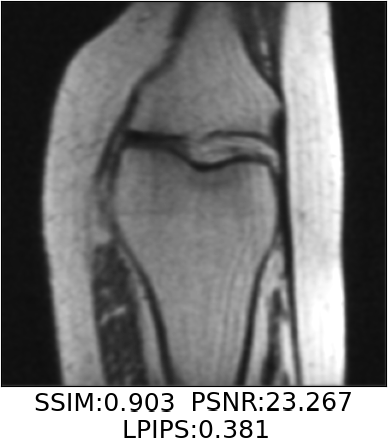} {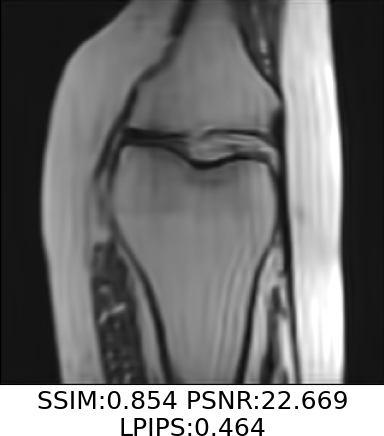}
	{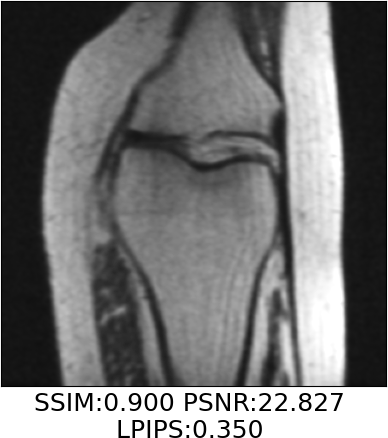}{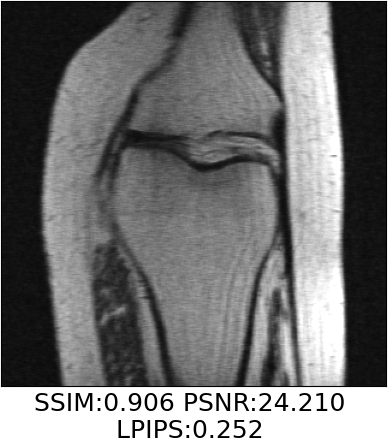} {R2R} {ZS-BID} {pLEM--} {pLEM (Ours)}
	\vspace{-2pt}
	\fourAcrossLabelsWidth[0.59]{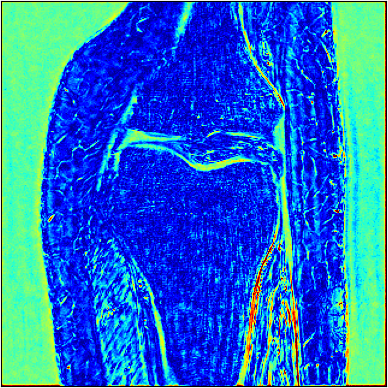} {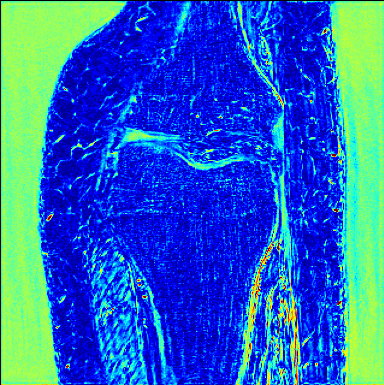}
	{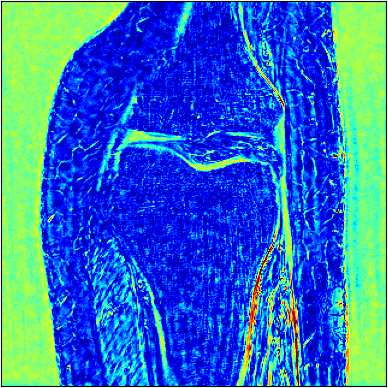}{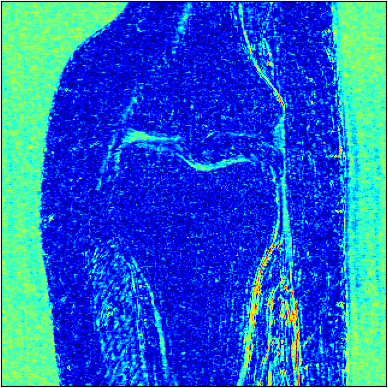} {Residual
		Mag. (R2R)} {Residual
		Mag. (ZS-BID)} {Residual
		Mag. (pLEM--)} {Residual
		Mag. (pLEM)}
	\vspace{-10pt}
	\caption
	{
		{\bf Results: Qualitative, MRI}.
		The ground truth, degraded test
		image, residual magnitude maps, DNN output images, and per-voxel uncertainty map from pLEM.
	}
	\label{fig:mri}
\end{figure*}

\begin{figure*}[!t]
	\fourAcrossLabelsWidth[0.58] {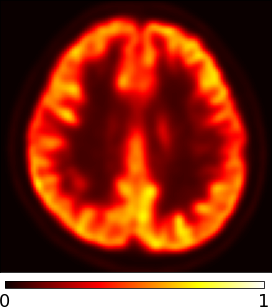} {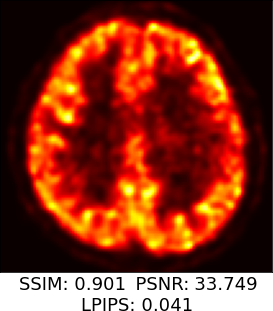} {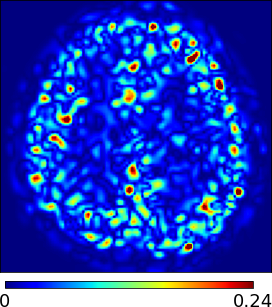} {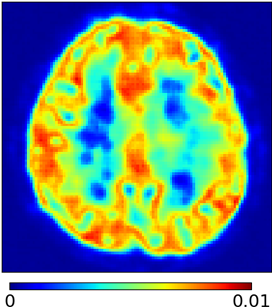} {Ground Truth} {Degraded Input} {Residual Magnitude (Input)} {Uncertainty Map: pLEM}
	\vspace{3pt}
	\fourAcrossLabelsWidth[0.58]{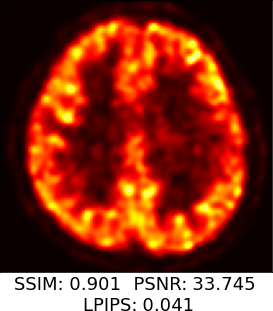} {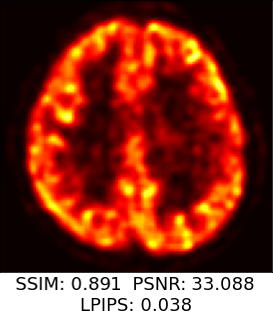} {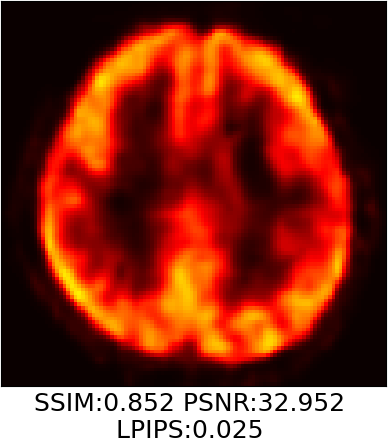} {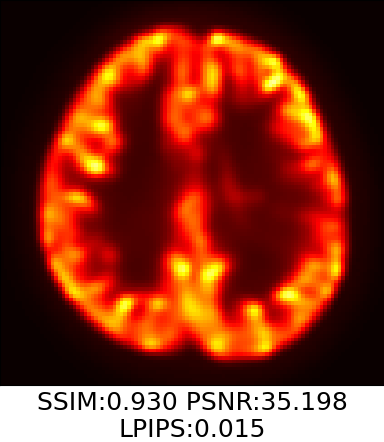} {N2N$^*$} {N2V} {DIP} {DDNM+}
	\vspace{-2pt}
	\fourAcrossLabelsWidth[0.59]{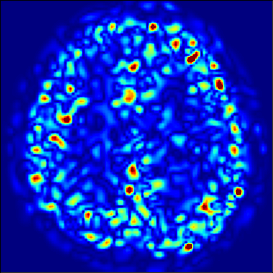} {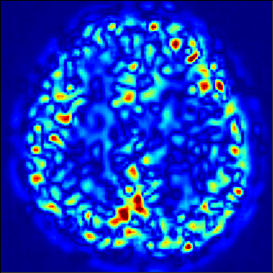}
	{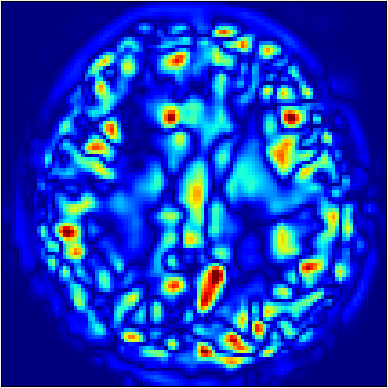} {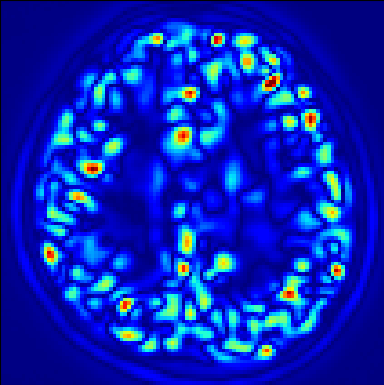} {Residual Mag. (N2N$^*$)} {Residual Mag. (N2V)} {Residual Mag. (DIP)} {Residual Mag. (DDNM+)}
	\vspace{3pt}
	\fourAcrossLabelsWidth[0.58]{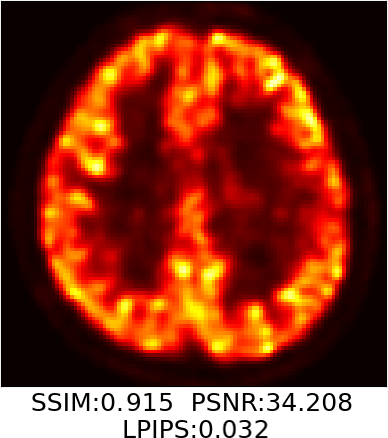} {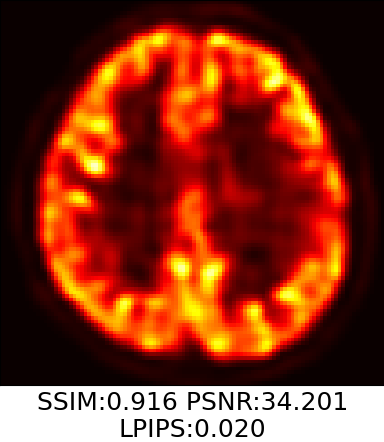} {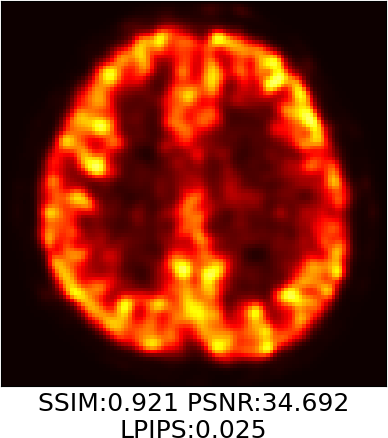} {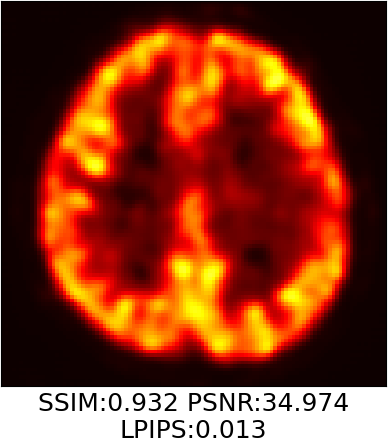} {R2R} {ZS-BID} {pLEM--} {pLEM (Ours)}
	\vspace{-2pt}
	\fourAcrossLabelsWidth[0.59]{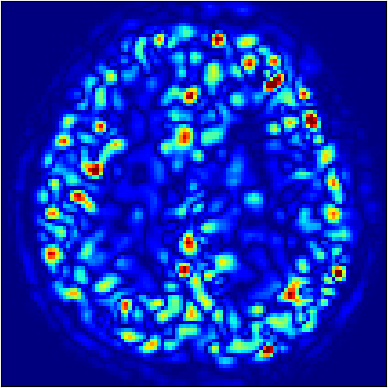} {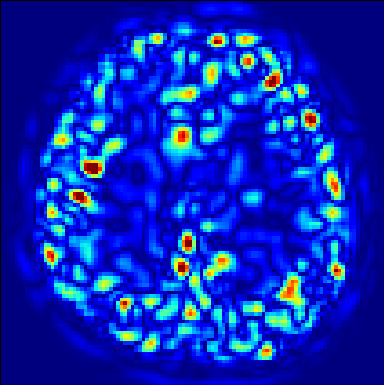}
	{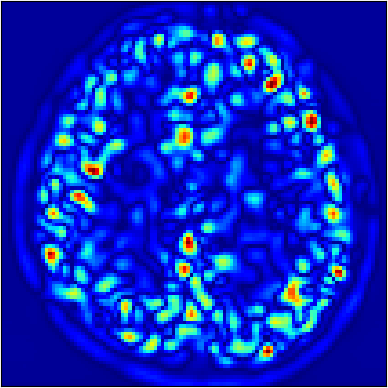} {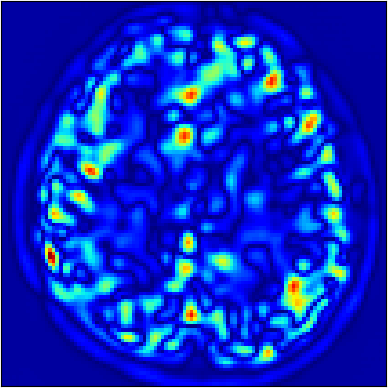} {Residual Mag. (R2R)} {Residual Mag. (ZS-BID)} {Residual Mag. (pLEM--)} {Residual Mag. (pLEM)}
	\vspace{-10pt}
	\caption
	{
		{\bf Results: Qualitative, PET}.
		The ground truth, degraded test
		image, residual magnitude maps, DNN output images, and per-voxel uncertainty map from pLEM.
	}
	\label{fig:pet}
\end{figure*}

\subsection{Quantitative and Qualitative Analysis}
Quantitative results (Table~\ref{table:ID_OOD}) clearly indicate that pLEM consistently outperforms baseline methods across different modalities and across ID and OOD data.
Some baselines perform well for specific imaging modalities, but they fail to generalize across all modalities possibly because of the variations in the spatial correlations underlying the degradation models, e.g., N2N$^*$ and N2V, designed for spatially-uncorrelated noise, perform much worse for PET compared to MRI.
The perturbation-based learning within R2R clearly offers benefits over its unperturbed version, i.e., N2N$^*$.However, R2R recorrupts the input image adhocly by introducing i.i.d. Gaussian noise  \revision{(with $\sigma=0.05, 0.03, 0.03$ for CT, MRI, PET respectively)} that is devoid of spatial correlations present in real-world degradations in the CT/MRI/PET images.
DIP, which is zero-shot, performs quite inconsistently across modalities and datasets, probably because it is
devoid of any learning stage that can leverage training data.
ZS-BID \revision{(with 2000, 2000 and 2500 iterations for CT, MRI and PET respectively)}, another zero-shot method, performs better than DIP and other methods designed for uncorrelated noise, owing to its implicit neural representations that retain local structural details while breaking noise correlations.
In contrast, DDNM+ \revision{(with noise parameter $\sigma_y=0.1,0.025,0.1$ for CT, MRI, PET respectively)}, which is ``zero-shot'' but leveraging pre-training using a large number of high-quality images, usually performs better than DIP, but not always better than ZS-BID. This is because DDNM+ suffers from the mismatch of the image characteristics between DDNM's pre-training dataset (ImageNet) and CT/MRI/PET images. 
DN-DP is another pre-trained diffusion model based ``zero-shot'' method, specifically designed for low-dose CT images \revision{(used here with the provided pre-trained cascaded diffusion models for 2D Chest CT).} Even though DN-DP has a dynamic noise estimation procedure to handle variations in input image quality, it struggles with performance consistency across test images/subjects. Being a zero-shot method, its performance can improve if we resort to subject/image-wise hyperparameter tuning, but such an approach is not in keeping with our current experiment design. Moreover, its larger number of free parameters make hyperparameter tuning a challenging task.
In contrast, the training based H2H method trained with the whole low-dose CT dataset performs quiet well for both ID and OOD data.

The three different data-driven stochastic perturbations $(A,B,C)$ introduced during pLEM learning include a combination of (i)~spatially-uncorrelated perturbations ($A,C$) that get directly added to the training images and (ii)~implicitly applied spatially-correlated perturbations (termed $B^*$ in Figure~\ref{fig:visPerturb}; discussed later) caused by the latent-space perturbations $B$. By
controlling hyperparameters $\alpha$ and $\beta$, we can tune the spatial correlations to match those in the
dataset of interest. This improves pLEM's performance over R2R, and also allows pLEM to adapt well to varying
degradation models in CT/MRI/PET images, leading to consistent performance across all modalities. In case of CT, pLEM's performance can be considered comparable to the CT-specific H2H method.
Our ablated version pLEM--, using EM but without modeling any perturbations ($A,B,C$ fixed to zero), is able to perform well for ID data, owing to the variational learning combined with Langevin diffusion. However, for OOD data, the performance of pLEM-- suffers more than that of pLEM. This clearly indicates that stochastic perturbation modeling leads to more robust learning.

\begin{figure}[!t]
	\oneWidth[0.45] {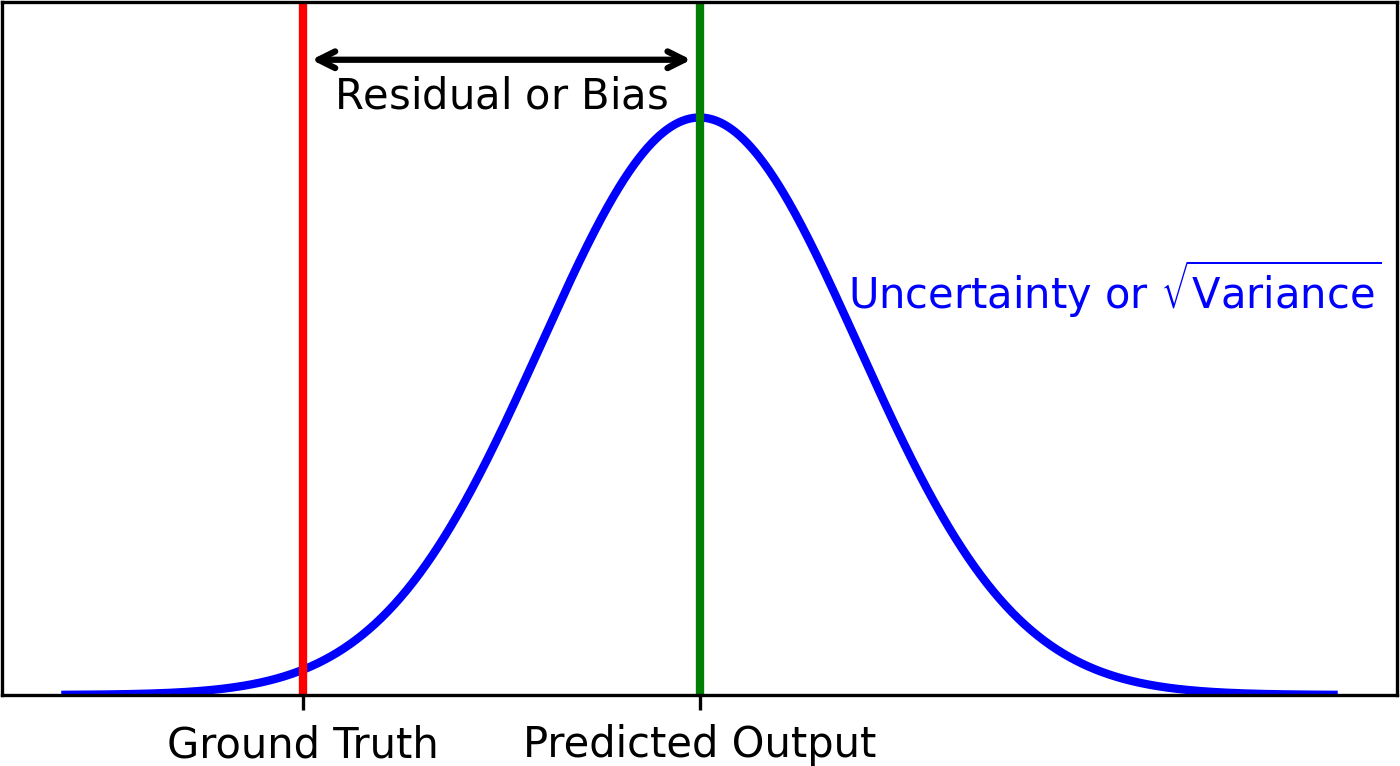}
	\caption
	{
		{\bf Bias and variance of the predicted output} are directly linked to its residual and uncertainty maps.
	}
	\label{fig:bv}
\end{figure}

\begin{table}[!t]
	\begin{tabular}{c|c|c|c}
		& \begin{tabular}[c]{@{}c@{}}Train Time\\ (minutes)\end{tabular} & \begin{tabular}[c]{@{}c@{}}Inference Time\\ (seconds)\end{tabular}                        & \begin{tabular}[c]{@{}c@{}}\#Parameters\\ (millions)\end{tabular} \\ \hline
		N2N*  & 208.46                                                     & 0.002                                                                               & 1.3                                                           \\
		N2V   & 221.74                                                     & 0.002                                                                               & 1.3                                                           \\
		DIP   & N/A                                                        & 53.70                                                                               & 0.6                                                           \\
		DDNM+ & N/A                                                        & 25.32                                                                               & 553                                                           \\
        R2R   & 170.38                                                     & 0.002                                                                               & 0.3                                                           \\
		ZS-BID& N/A                                                        & 109.52                                                                              & 0.99                                                           \\
		DN-DP & N/A                                                        & 90.49                                                                                & 97.8                                                           \\
		\hline
        pLEM  & 295.12                                                     & \begin{tabular}[c]{@{}c@{}}0.003/0.689\\ (without/with\\  uncertainty)\end{tabular} & 1.3                                                          
	\end{tabular}
	\caption
	{
		\textbf{Training times and (per-image) inference times} for pLEM and other methods.
	}
	\label{table:Time}
\end{table}

Figures~\ref{fig:ct}, \ref{fig:mri}, and \ref{fig:pet} show the outputs produced by the
methods, along with their residual magnitude (absolute difference between the output and the
ground-truth) maps, and the uncertainty for the pLEM outputs.
Comparison of the residual magnitude maps indicates that, in general, outputs produced by pLEM tend to be closest to the ground-truth.

The residual map and the uncertainty map for a particular output can be interpreted as the bias and standard deviation associated with the DNN output. Specifically, the residual map indicates how far from the ground truth the DNN output lies; and the uncertainty map indicates how much variability is likely (per-pixel) in the DNN output. Figure~\ref{fig:bv} illustrates this relationship.

\subsection{Time Analysis}
\label{sec:time}

Table~\ref{table:Time} summarizes the model sizes, training times, and the (per-image) inference times, for pLEM and other methods, for the CT dataset. All timings have been measured on an NVIDIA RTX A6000 GPU.
While the zero-shot methods DIP, DDNM+, ZS-BID and DN-DP have no training time, their inference is much slower because of multiple passes over the model. Despite DDNM+'s very large model size, it is faster than DIP because DDNM+ needs far fewer iterations (it strongly leveraging pre-training) compared to DIP (which is optimized from scratch). ZS-BID and DN-DP, while having smaller model sizes than DDNM+, are slower in inference. For ZS-BID, this is due to the larger number of iterations required for convergence, and for DN-DP, this is due to the cascaded two-stage inference mechanism.
The training-based methods, i.e., N2N*, N2V, R2R, and pLEM, have similar model sizes and the variations in their training times stem from differences in their optimizers, learning rates, and learning strategies.
pLEM has a longer training time because of the sampling-based variational learning as well as the sampling for the stochastic perturbations. The inference times for these training-based methods are similar; this includes the inference time for pLEM when it does not produce the uncertainty map. pLEM's inference is slower when it needs to produce the uncertainty map because of the underlying sampling of the latent variable.

\subsection{Analyzing Sampling Algorithms}
\label{sec:sampling}

pLEM utilizes a Monte-Carlo EM based learning formulation, wherein Langevin diffusion sampling is used for both the latent variable $H$ and the perturbations $A,B,C$. While there are multiple choices available for an MCMC sampling scheme, we choose Langevin sampling for its computational efficiency. Theoretically, if the step size $\epsilon \rightarrow 0$ and the number of updates $L \rightarrow \infty$, Langevin sampling is guaranteed to produce samples from the required distribution. In practice however, $\epsilon$ and $L$ have finite values which may lead to a deviation from the theoretical guarantees, and some error in the produced sample set. Nevertheless, such approximations are typical in variational deep learning methods, and these get absorbed within the stochasticity in the optimization process (e.g., through mini batches, SGD/Adam, dropouts, etc.). In the following sub-sections, we perform a comparative analysis between our current Langevin sampling approach and an alternative MCMC approach and we also perform a sensitivity analysis of our current pLEM approach with respect to the parameter $L$.

\subsubsection{Comparing Sampling Algorithms}
\label{sec:mala}

The Metropolis-adjusted Langevin algorithm (MALA), first proposed in \cite{mala}, is a modified sampling scheme that aims to improve the convergence properties of the Langevin sampling algorithm and produces more accurate sample sets. It introduces a Metropolis-Hastings style accept/reject decision for each candidate sample produced by Langevin sampling. 
In pLEM's learning framework, we can adopt the MALA algorithm for sampling $H$ and $A,B,C$. Let $h$ be the last generated accepted sample for $H$. Then, Equation~\ref{eq:LangSampleH} produces a new candidate sample $h'$. MALA accepts/rejects this candidate $h'$ based on the acceptance ratio
\begin{flalign}
	 \min \bigg(1, \frac{P(h'|\mathcal{S}^{\text{XR}}, \mathcal{S}^{\text{ABC}})V(h|h')}{P(h|\mathcal{S}^{\text{XR}}, \mathcal{S}^{\text{ABC}})V(h'|h)}\bigg)
\end{flalign}
where
\revision{
\begin{flalign}
& V(h'|h) \propto 
\nonumber \\
& \exp \bigg(-\frac{1}{4\epsilon_H} \Big\| h'-h-\epsilon_H \nabla_h\log P(h|\mathcal{S}^{\text{XR}}, \mathcal{S}^{\text{ABC}}) \Big\|_F^2 \bigg).
\end{flalign}}
MALA introduces similar accept/reject decision steps for sampling $A,B,C$, which adds to the  computational costs. 

Table~\ref{table:MALA} summarizes the performance of two models for the CT dataset: (i)~the standard pLEM framework that utilizes Langevin sampling and (ii)~a modified framework that utilizes MALA sampling in place of Langevin sampling. While the performance of the two models is fairly similar, the MALA algorithm increases the training time significantly. \revision{The accept/reject decision in MALA (and other Metropolis-Hastings style MCMC algorithms) entail that a larger number of samples need to be generated out of which some will be rejected. In contrast, the Langevin sampling algorithm essentially accepts all the generated samples. This significantly changes the computational cost for collecting the same number of samples from the two sampling algorithms. With multiple variables to be sampled and repeated sampling over a large number of training epochs, the difference in computational cost can compound to very large differences in training time, as demonstrated in Table~\ref{table:MALA}.  }

\begin{table}[!t]
	\centering
	\begin{tabular}{c|c|c|c|c}
		Method & SSIM$\uparrow$  & PSNR$\uparrow$   & LPIPS$\downarrow$ & Train Time\\ \hline
		pLEM & 0.881 & 35.948 & 0.103 & 295.12 min.       \\
		MALA   & 0.880 & 35.898 & 0.105 & 1008.41 min.
	\end{tabular}
	\caption
	{
		\textbf{Comparing Langevin sampling and MALA sampling: }
		Error values and training time for ID CT dataset. For comparable performance, MALA requires a much longer training time.		
	}
	\label{table:MALA}
\end{table}

\begin{table}[!t]
	\centering
	\begin{tabular}{c|c|c|c|c}
		L  & SSIM$\uparrow$  & PSNR$\uparrow$   & LPIPS$\downarrow$ & Train Time \\ \hline
		1  & 0.869 & 35.774 & 0.103 & 101.66     \\
		5  & 0.881 & 35.948 & 0.103 & 295.12     \\
		10 & 0.880 & 35.882 & 0.101 & 637.26    
	\end{tabular}
	\caption
	{
		\textbf{Sensitivity to number of updates ($L$) in Langevin sampling: }
		Error values and training time for ID CT dataset. A high value of $L=10$ incurs a much longer train time but does not significantly improve the performance over $L=5$.
	}
	\label{table:L-sensitivity}
\end{table}

\subsubsection{Sensitivity analysis for $L$}

In our present pLEM algorithm, the number of Langevin updates, $L$ for both the latent variable $H$ and the stochastic perturbations $A$, $B$ and $C$ have been set to a fixed value of 5. Table~\ref{table:L-sensitivity} summarizes the variation in performance for the pLEM method with varying $L$ values for the CT dataset. With increasing $L$ value, the train time increases as expected. When the value increases from $L=1$ to $L=5$, we can observe an improvement in the performance, but when the value increases from $L=5$ to $L=10$, there is no significant further performance improvement. This indicates that beyond a point, increasing the number of updates in the sampling process does not lead to impactful improvements in the sample pool. Hence, we choose the value of $L=5$ in all our current experiments.

\begin{figure*}[!t]
	%
	\fourAcrossLabelsWidth[0.73] {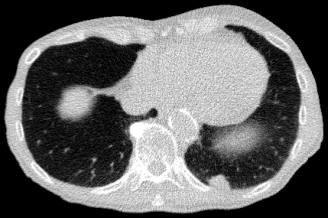} {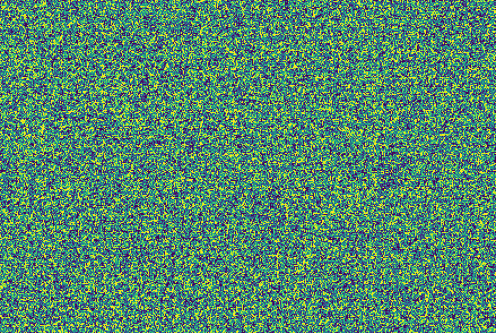}{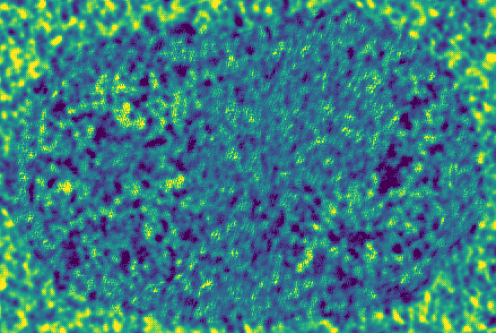}{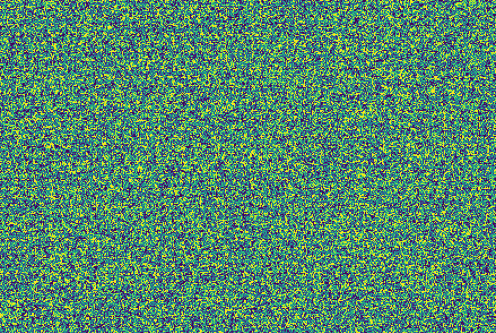} {$X$} {$A$} {$B^*$} {$C$}
	\vspace{-10pt}
	\caption
	{
		{\bf Visualizing Perturbations in Spatial Domain.}
		%
		For an example CT input $X$, the effect $B^*$ of perturbations $B$ in latent space has much stonger spatial
		correlations than $(A,C)$.
	}
	\label{fig:visPerturb}
\end{figure*}

\begin{figure*}[!t]
	%
	\fourAcrossLabelsWidth[0.73] {img/ct/delta_165/ld.png} {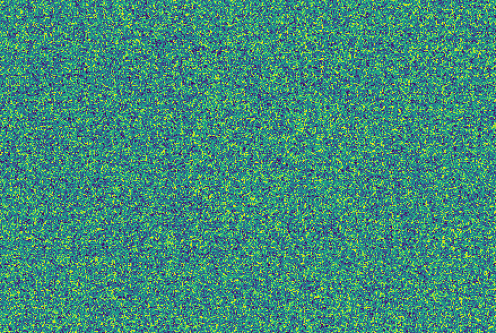}{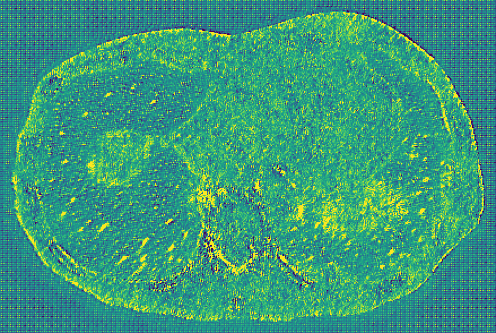}{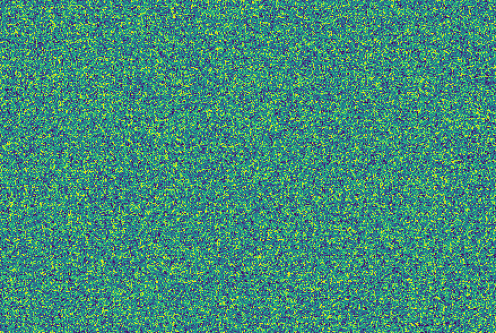} {$X$} {$A$} {$B^*$} {$C$}
	\vspace{-10pt}
	\caption
	{
		{\bf Visualizing Perturbations with Self-Attention in Spatial Domain.}
		$B^*$ is a lot more strongly informed by the input image structure, while $A$ and $C$ remain largely unimpacted by the addition of the SA modules.
	}
	\label{fig:visSA}
\end{figure*}

\subsection{The Role of Perturbations in pLEM}
\label{sec:perturb}

From the comparison between pLEM and pLEM-- in Table~\ref{table:ID_OOD}, we can clearly observe that the stochastic perturbations in pLEM lead to enhanced performance and robustness. To further understand the role of stochastic perturbations in pLEM learning, we perform two types of analyses. First, we perform a detailed ablation study to understand individual contributions of the perturbations $A$, $B$ and $C$ and we visualize the perturbations as  images to gain some insight into their structure and their relationship to input data. Second, we design a modified pLEM framework, called pLEM+SA, that models each perturbation with a self-attention mechanism. The goal of pLEM+SA is to better understand the impact of the perturbation structures on overall performance.

\subsubsection{Analyzing Perturbations in pLEM}

We design ablated versions of the pLEM framework, called pLEM--A, pLEM--B and pLEM--C which remove one of the perturbations ($A$, $B$ and $C$ respectively) from the training framework. Additionally, we have the method pLEM-- that removes all three. The results for ID and OOD CT data are summarized in Table~\ref{table:ABC-ablation}. We can observe that each perturbation's removal results in some degradation in performance, which clearly indicates the importance of each perturbation in the overall pLEM framework.

\begin{table}[]
	\centering
	\begin{tabular}{c|c|c|c|c}
		& Method  & SSIM$\uparrow$  & PSNR$\uparrow$   & LPIPS$\downarrow$ \\ \hline
		\multirow{5}{*}{ID}  & pLEM    & 0.881 & 35.948 & 0.103 \\
		& pLEM--A & 0.872 & 35.595 & 0.107 \\
		& pLEM--B & 0.846 & 35.361 & 0.108 \\
		& pLEM--C & 0.873 & 35.830 & 0.104 \\
		& pLEM--  & 0.831 & 34.780 & 0.113 \\ \hline
		\multirow{5}{*}{OOD} & pLEM    & 0.726 & 33.646 & 0.156 \\
		& pLEM--A & 0.715 & 33.562 & 0.158 \\
		& pLEM--B & 0.701 & 33.453 & 0.159 \\
		& pLEM--C & 0.708 & 33.585 & 0.158 \\
		& pLEM--  & 0.689 & 33.060 & 0.162
	\end{tabular}
	\caption
	{
		\textbf{Ablation study for stochastic perturbations: }
		Error values for the CT dataset. Removing each of the perturbations $A$, $B$ and $C$ results in degradation of performance indicating the significance of all three.
		}
		\label{table:ABC-ablation}
\end{table}

For any specific input image $X$, we visualize the perturbations $(A,C)$ directly as images, and visualize effect of $B$ (defined in latent space) in the spatial domain as follows.
For an input image $X$ with latent encoding $H := \mathcal{E}^\mu (X; \theta^E)$, we propose to visualize the effect of the latent-space perturbation $B$ by optimizing an equivalent input-domain perturbation $B^*$ using gradient descent as
\begin{flalign}
	B^* = \arg \min_{B'} \| \mathcal{E}^\mu (X + B'; \theta^E) - (H + B) \|_2^2.
\end{flalign}
Figure~\ref{fig:visPerturb} shows the perturbations for an example CT input. The convolutional structure within the encoder leads to high spatial correlations in $B^*$ compared to $A$ and $C$.
pLEM can adapt perturbations to specific applications or types of degradations by controlling $\alpha, \beta$; a relative increase in $\beta$ leads to larger magnitudes in the spatially-correlated $B^*$ compared to $A,C$.
Indeed, pLEM's results in this paper use different values of $\alpha, \beta$ for CT, MRI, PET (all voxel values scaled to $[0,1]$): (i)~for CT: $\alpha = 0.05$ and $\beta = 0.05$, (ii)~for MRI $\alpha = 0.05$ and $\beta = 0.1$, and (iii)~for PET: $\alpha = 0.01$ and $\beta = 0.5$.

\subsubsection{Analyzing Perturbations in pLEM+SA}
In pLEM+SA, we add a simple spatial self-attention (SA) module consisting of a single convolutional layer with kernel size 7 to each of the perturbations. As a results, the input to the network encoder is $X+W^AA$, the input to the network decoder is $H+W^BB$ and the perturbed reference image at output end is $R+W^CC$, where $W^A, W^B, W^C$ are the weight matrices obtained from each respective SA module. The motivation for adding the SA modules is that the learnt weight matrices should allow for more flexibility in the perturbations. The bounds defined on the perturbations by their respective priors are the same for each component/pixel of the perturbations, but the differences in the per-component/per-pixel weights obtained from the SA modules can help in effectively increasing/decreasing the bounds independently for each component/pixel.

\begin{table}[!t]
	\centering
	\begin{tabular}{c|c|c|c|c}
		& Method & SSIM$\uparrow$  & PSNR$\uparrow$   & LPIPS$\downarrow$ \\ \hline
		\multirow{2}{*}{ID}  & pLEM   & 0.881 & 35.948 & 0.103 \\
		& pLEM+SA  & 0.884 & 36.280 & 0.097 \\ \hline
		\multirow{2}{*}{OOD} & pLEM   & 0.726 & 33.646 & 0.156 \\
		& pLEM+SA  & 0.727 & 34.002 & 0.149
	\end{tabular}
	\caption
	{
		\textbf{Comparing pLEM and pLEM+SA: }
		Error values for ID and OOD CT dataset. The addition of the SA modules leads to some performance improvement.
	}
	\label{table:SA}
\end{table}

\begin{figure}[!t]
	\twoAcrossLabelsHeight [0.2]{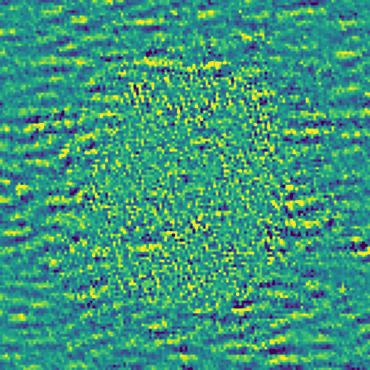}{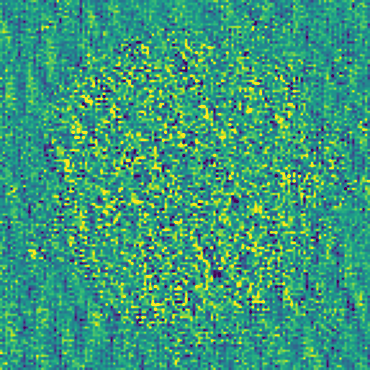}{$B^*$ - pLEM}{$B^*$ - pLEM+SA}
	\caption
	{
		{\bf Visualizing latent space perturbations} $B^*$ for pLEM and pLEM+SA for an example PET input. The addition of the SA module does not impact $B^*$ drastically for PET, in comparison to CT.
	}
	\label{fig:visSA-PET}
\end{figure}

Table~\ref{table:SA} summarizes the performance of the pLEM and pLEM+SA methods for the CT dataset for both ID and OOD data. The pLEM+SA model performs better than pLEM in a majority of the metrics. In Figure~\ref{fig:visSA}, we visualize the perturbations $A,B^*,C$ for the pLEM+SA model trained for an example CT image. In comparison to Figure~\ref{fig:visPerturb}, perturbations $A$ and $C$ continue to show very similar fine-grained structure. However, the addition of the SA module has a significant impact on $B^*$. The perturbation is now more highly informed by the structure of the input image $X$, with many of the finer structural details of $X$ now also being visible in $B^*$. The enhanced perturbation learning is responsible for the improved model performance.

However, these observations do not generalize across all imaging modalities. For instance, pLEM+SA and pLEM give fairly similar performance for the PET dataset. Figure~\ref{fig:visSA-PET} visualizes the perturbations $B^*$ for pLEM+SA and pLEM for the PET dataset. Unlike CT, the addition of the SA module does not have a dramatic impact on the structures observed in the two perturbations, with a similar level of structural detail in both. This might be due to the structural nature of the input modality itself. While CT images have a lot of fine structural details, PET images tend to be smoother. While the SA module is able to enhance perturbation learning by infusing more structural details in the latent space perturbations, if the input modality itself does not contain a lot of fine structures, the SA module may not necessarily help improve performance.

\section{Conclusion}

We propose a brand-new formulation for DNN learning founded in Bayesian modeling and inference that incorporates (i)~a novel statistically-motivated scheme for low-density sampling of perturbations, for regularization during DNN learning, and (ii)~high-density (the usual)
sampling of the latent variable for variational modeling and uncertainty estimation.
Furthermore, we leverage perturbation sampling for data-driven automatic generation of realistic degraded instances, thereby improving over adhoc degradation models (e.g., i.i.d. Gaussian perturbations) in existing methods (like R2R), and eliminating the demand for multiple acquired degraded images per scene (like N2N).
The overarching Bayesian framework subsumes distribution modeling in latent space, enabling uncertainty estimation, and DNN-parameter estimation using a novel EM algorithm with Langevin sampling in latent space.
We also propose a practically stable version of the Langevin sampler for low-density sampling of the perturbations.
The proposed learning framework is theoretically extendable to other image quality enhancement or image-to-image translation tasks.
We leverage our Bayesian learning framework for unsupervised image-quality enhancement of images exhibiting spatially-correlated degradations; specifically, for improving the quality of (reconstructed) images resulting from lower doses in X-ray computed tomography, lower doses in positron-emission tomography, and undersampling and noise in magnetic resonance imaging.
Results on multiple publicly available datasets demonstrate the benefits of our DNN framework, over several existing methods, on in-distribution and out-of-distribution images.
Our DNN framework enables robust learning along with uncertainty estimation, which is likely to positively impact any downstream tasks such as segmentation, classification, treatment planning, or decision making.


\acks{This work was supported by Microsoft Research India’s 2024 PhD Award. }

%
\ethics{The work follows appropriate ethical standards in conducting research and writing the manuscript, following all applicable laws and regulations regarding treatment of animals or human subjects.}

\coi{No conflicts of interest.}

\data{All datasets used in the paper are publicly available: CT dataset made available in open access by TCIA \citep{tcia,rider}; PET dataset by University of Bern, Switzerland and Shanghai Jiao Tong University, China~\citep{Xue2022}; MRI dataset by NYU Langone Health~\citep{Knoll2020}. }

\bibliography{references}

\begin{thebibliography}{45}
\providecommand{\natexlab}[1]{#1}
\providecommand{\url}[1]{\texttt{#1}}
\expandafter\ifx\csname urlstyle\endcsname\relax
  \providecommand{\doi}[1]{doi: #1}\else
  \providecommand{\doi}{doi: \begingroup \urlstyle{rm}\Url}\fi

\bibitem[Chen et~al.(2023)Chen, Yang, Lai, and Xie]{Chen2023ICCV}
Z.~Chen, L.~Yang, J.~Lai, and X.~Xie.
\newblock Cu{N}e{RF}: Cube-based neural radiance field for zero-shot medical
  image arbitrary-scale super resolution.
\newblock In \emph{IEEE/CVF Int. Conf. on Comp. Vision}, pages 21185--21195,
  October 2023.

\bibitem[Chung et~al.(2022)Chung, Sim, Ryu, and Ye]{Chung2022}
H.~Chung, B.~Sim, D.~Ryu, and J.C. Ye.
\newblock Improving diffusion models for inverse problems using manifold
  constraints.
\newblock \emph{Advances in Neural Information Processing Systems},
  35:\penalty0 25683--25696, 2022.

\bibitem[Clark et~al.(2013)Clark, Vendt, Smith, Freymann, Kirby, Koppel, Moore,
  Phillips, Maffitt, Pringle, Tarbox, and Prior]{tcia}
K.~Clark, B.~Vendt, K.~Smith, J.~Freymann, J.~Kirby, P.~Koppel, S.~Moore,
  S.~Phillips, D.~Maffitt, M.~Pringle, L~Tarbox, and F~Prior.
\newblock The {C}ancer {I}maging {A}rchive ({TCIA}): Maintaining and operating
  a public information repository.
\newblock \emph{J. Digital Imaging}, 26(6):\penalty0 1045--57, 2013.

\bibitem[Ding et~al.(2018)Ding, Long, Zhang, and Fessler]{Ding2018}
Q.~Ding, Y.~Long, X.~Zhang, and J.~Fessler.
\newblock Modeling mixed {P}oisson-{G}aussian noise in statistical image
  reconstruction for {X}-ray {CT}.
\newblock In \emph{Imag. Form. X-ray Comp. Tomo.}, pages 399--402, 2018.

\bibitem[Farquhar and Gal(2022)]{WhatOODis}
S.~Farquhar and Y.~Gal.
\newblock What {'Out-of-distribution'} is and is not.
\newblock In \emph{{Adv. Neural Inform. Process. Syst. ML} Safety Workshop},
  pages 1--7, 2022.

\bibitem[Hazan et~al.(2016)Hazan, Papandreou, and Tarlow]{PerturbOptStatBook}
T.~Hazan, G.~Papandreou, and D.~Tarlow.
\newblock \emph{Perturbations, optimization, and statistics}.
\newblock MIT Press, 2016.

\bibitem[He et~al.(2024)He, Shen, Fang, Xiao, Tang, Zhang, Zuo, Guo, and
  Li]{He2024}
C.~He, Y.~Shen, C.~Fang, F.~Xiao, L.~Tang, Y.~Zhang, W.~Zuo, Z.~Guo, and X.~Li.
\newblock Diffusion models in low-level vision: A survey.
\newblock \emph{arXiv:2406.11138}, 2024.

\bibitem[Hinton(2012)]{dropout}
G.~E. Hinton.
\newblock Improving neural networks by preventing co-adaptation of feature
  detectors.
\newblock \emph{arXiv preprint arXiv:1207.0580}, 2012.

\bibitem[Huang et~al.(2025)Huang, Li, Zhou, and Hu]{Huang2025}
J.~Huang, X.~Li, G.~Zhou, and W.~Hu.
\newblock Self-supervised learning for {MRI} reconstruction through mapping
  resampled k-space data to resampled k-space data.
\newblock \emph{Magnetic Resonance Imaging}, 121:\penalty0 110404, 2025.
\newblock ISSN 0730-725X.

\bibitem[Kiefer and Wolfowitz(1952)]{SGD}
J.~Kiefer and J.~Wolfowitz.
\newblock Stochastic estimation of the maximum of a regression function.
\newblock \emph{The Annals of Mathematical Statistics}, 23\penalty0
  (3):\penalty0 462 -- 466, 1952.

\bibitem[Kingma and Ba(2015)]{Adam}
D.~P. Kingma and J.~Ba.
\newblock Adam: A method for stochastic optimization.
\newblock \emph{Int. Conf. on Learning Representations}, 2015.

\bibitem[Kingma and Welling(2014)]{vae}
D.~P. Kingma and Ma. Welling.
\newblock Auto-encoding variational {B}ayes.
\newblock In \emph{Int. Conf. on Learning Representations}, 2014.

\bibitem[Knoll et~al.(2020)Knoll, Zbontar, Sriram, Muckley, Bruno, Defazio,
  Parente, Geras, Katsnelson, Chandarana, Zhang, Drozdzalv, Romero, Rabbat,
  Vincent, Pinkerton, Wang, Yakubova, Owens, Zitnick, Recht, Sodickson, and
  Lui]{Knoll2020}
F.~Knoll, J.~Zbontar, A.~Sriram, M.~Muckley, M.~Bruno, A.~Defazio, M.~Parente,
  K.~Geras, J.~Katsnelson, H.~Chandarana, Z.~Zhang, M.~Drozdzalv, A.~Romero,
  M.~Rabbat, P.~Vincent, J.~Pinkerton, D.~Wang, N.~Yakubova, E.~Owens,
  L.~Zitnick, M.~Recht, D.~Sodickson, and Y.~Lui.
\newblock fast{MRI}: A publicly available raw k-space and {DICOM} dataset of
  knee images for accelerated {MR} image reconstruction using machine learning.
\newblock \emph{Radiology: Artificial Intelligence}, 2\penalty0 (1), 2020.

\bibitem[Korkmaz et~al.(2022)Korkmaz, Dar, Yurt, Özbey, and
  Çukur]{Korkmaz2022TMI}
Y.~Korkmaz, S.U.H. Dar, M.~Yurt, M.~Özbey, and T.~Çukur.
\newblock Unsupervised {MRI} reconstruction via zero-shot learned adversarial
  transformers.
\newblock \emph{IEEE Trans. on Med. Img.}, 41\penalty0 (7):\penalty0
  1747--1763, 2022.

\bibitem[Krull et~al.(2019)Krull, Buchholz, and Jug]{Krull2019}
A.~Krull, T.~Buchholz, and F.~Jug.
\newblock Noise2{V}oid - learning denoising from single noisy images.
\newblock In \emph{IEEE/CVF Conf. on Comp. Vision and Pattern Recognition},
  pages 2124--32, 2019.

\bibitem[Lambert et~al.(2024)Lambert, Forbes, Doyle, Dehaene, and
  Dojat]{Lambert2024}
B.~Lambert, F.~Forbes, S.~Doyle, H.~Dehaene, and M.~Dojat.
\newblock Trustworthy clinical {AI} solutions: A unified review of uncertainty
  quantification in deep learning models for medical image analysis.
\newblock \emph{Artificial Intelligence in Medicine}, 150:\penalty0 102830,
  2024.

\bibitem[Lehtinen et~al.(2018)Lehtinen, Munkberg, Hasselgren, Laine, Karras,
  Aittala, and Aila]{Lehtinen2018}
J.~Lehtinen, J.~Munkberg, J.~Hasselgren, S.~Laine, T.~Karras, M.~Aittala, and
  T.~Aila.
\newblock {N}oise2{N}oise: Learning image restoration without clean data.
\newblock In \emph{Int. Conf. Mach. Learn.}, volume~80, pages 2965--74, 2018.

\bibitem[Li et~al.(2023)Li, Ren, Jin, Lan, Wang, Zeng, Wang, and Chen]{Li2023}
X.~Li, Y.~Ren, X.~Jin, C.~Lan, X.~Wang, W.~Zeng, X.~Wang, and Z.~Chen.
\newblock Diffusion models for image restoration and enhancement -- a
  comprehensive survey.
\newblock \emph{arXiv:2308.09388}, 2023.

\bibitem[Liu et~al.(2025)Liu, Xie, Liu, Cheng, Diao, Tan, and
  Liang]{Liu2025Med}
X.~Liu, Y.~Xie, C.~Liu, J.~Cheng, S.~Diao, S.~Tan, and X.~Liang.
\newblock Diffusion probabilistic priors for zero-shot low-dose {CT} image
  denoising.
\newblock \emph{Medical Physics}, 52\penalty0 (1):\penalty0 329--345, 2025.

\bibitem[Muzi et~al.(2015)Muzi, Wanner, and Kinahan]{rider}
P.~Muzi, M.~Wanner, and P.~Kinahan.
\newblock Data from {RIDER} {L}ung {PET-CT}, 2015.

\bibitem[Pang et~al.(2021)Pang, Zheng, Quan, and Ji]{Pang2021}
T.~Pang, H.~Zheng, Y.~Quan, and H.~Ji.
\newblock Recorrupted-to-recorrupted: Unsupervised deep learning for image
  denoising.
\newblock In \emph{IEEE/CVF Conf. on Comp. Vision and Pattern Recognition},
  pages 2043--2052, June 2021.

\bibitem[Papandreou and Yuille(2011)]{PerturbMAP}
G.~Papandreou and A.~L. Yuille.
\newblock Perturb-and-map random fields: Using discrete optimization to learn
  and sample from energy models.
\newblock In \emph{IEEE/CVF Int. Conf. on Comp. Vision}, pages 193--200, 2011.

\bibitem[Parisi(1981)]{langevin}
G.~Parisi.
\newblock Correlation functions and computer simulations.
\newblock \emph{Nuclear Physics B}, 180\penalty0 (3):\penalty0 378--384, 1981.
\newblock ISSN 0550-3213.

\bibitem[Quan et~al.(2022)Quan, Chen, Zheng, and Ji]{Quan2022}
Y.~Quan, Z.~Chen, H.~Zheng, and H.~Ji.
\newblock Learning deep non-blind image deconvolution without ground truths.
\newblock In \emph{Comp. Vision -- ECCV 2022}, pages 642--659, 2022.

\bibitem[Quan et~al.(2025)Quan, Zheng, Ma, and Ji]{Quan2025CVPR}
Y.~Quan, T.~Zheng, Z.~Ma, and H.~Ji.
\newblock Zero-shot blind-spot image denoising via implicit neural sampling.
\newblock In \emph{IEEE/CVF Conf. on Comp. Vision and Pattern Recognition},
  pages 7502--7512, 2025.

\bibitem[Remedios et~al.(2024)Remedios, Wei, Dewey, Carass, Pham, and
  Prince]{Remedios2024}
S.~W. Remedios, S.~Wei, B.~E. Dewey, A.~Carass, D.~L. Pham, and J.~L. Prince.
\newblock {Pushing the limits of zero-shot self-supervised super-resolution of
  anisotropic {MR} images}.
\newblock In \emph{Medical Imaging 2024: Image Processing}, volume 12926, page
  1292606. SPIE, 2024.

\bibitem[Roberts and Tweedie(1996)]{mala}
G.~O. Roberts and R.~L. Tweedie.
\newblock {Exponential convergence of Langevin distributions and their discrete
  approximations}.
\newblock \emph{Bernoulli}, 2\penalty0 (4):\penalty0 341 -- 363, 1996.

\bibitem[Sample et~al.(2024)Sample, Rahmim, Uribe, B{\'e}nard, Wu, Fedrigo, and
  Clark]{Sample2024}
C.~Sample, A.~Rahmim, C.~Uribe, F.~B{\'e}nard, J.~Wu, R.~Fedrigo, and H.~Clark.
\newblock Neural blind deconvolution for deblurring and supersampling {PSMA
  PET}.
\newblock \emph{Physics in Medicine \& Biology}, 69\penalty0 (8):\penalty0
  085025, 2024.

\bibitem[Sharma and Awate(2024{\natexlab{a}})]{Sharma2024Icip}
V.~Sharma and S.~P. Awate.
\newblock Adversarial {EM} for partially-supervised image-quality enhancement:
  {A}pplication to low-dose {PET} imaging.
\newblock In \emph{IEEE Int. Conf. on Img. Processing}, pages 4007--4013,
  2024{\natexlab{a}}.

\bibitem[Sharma and Awate(2024{\natexlab{b}})]{Sharma2024Media}
V.~Sharma and S.~P. Awate.
\newblock Adversarial em for variational deep learning: {A}pplication to
  semi-supervised image quality enhancement in low-dose {PET} and low-dose
  {CT}.
\newblock \emph{Med. Img. Analysis}, 97:\penalty0 103291, 2024{\natexlab{b}}.
\newblock ISSN 1361-8415.

\bibitem[Sharma and Awate(2025)]{Sharma2025Ipmi}
V.~Sharma and S.~P. Awate.
\newblock Bayesian learning with stochastic perturbations and langevin
  expectation maximization for unsupervised {DNN} image quality enhancement.
\newblock In \emph{Info. Processing in Med. Img.}, pages 265--279, Cham, 2025.
  Springer Nature Switzerland.
\newblock ISBN 978-3-031-96628-6.

\bibitem[Sharma et~al.(2022)Sharma, Khurana, Yenamandra, and Awate]{Sharma2022}
V.~Sharma, A.~Khurana, S.~Yenamandra, and S.P. Awate.
\newblock Semi-supervised deep expectation-maximization for low-dose {PET-CT}.
\newblock In \emph{IEEE Int. Symposium on Biomedical Img.}, pages 1--5, 2022.

\bibitem[Soh and Cho(2022)]{Soh2022}
J.~W. Soh and N.~I. Cho.
\newblock Variational deep image restoration.
\newblock \emph{IEEE Trans. on Img. Processing}, 31:\penalty0 4363--4376, 2022.

\bibitem[Song et~al.(2021)Song, Yang, and Dutta]{Song2021}
T.~Song, F.~Yang, and J.~Dutta.
\newblock Noise2{V}oid: unsupervised denoising of {PET} images.
\newblock \emph{Phy. Med. Biol.}, 66\penalty0 (21):\penalty0 214002, 2021.

\bibitem[Ulyanov et~al.(2018)Ulyanov, Vedaldi, and Lempitsky]{Ulyanov2018}
D.~Ulyanov, A.~Vedaldi, and V.~Lempitsky.
\newblock Deep image prior.
\newblock In \emph{IEEE/CVF Conf. on Comp. Vision and Pattern Recognition},
  pages 9446--54, 2018.

\bibitem[Wang et~al.(2023)Wang, Yu, and Zhang]{Wang2023ICLR}
Y.~Wang, J.~Yu, and J.~Zhang.
\newblock Zero-shot image restoration using denoising diffusion null-space
  model.
\newblock In \emph{Int. Conf. on Learning Representations}, 2023.

\bibitem[Wu and Jin(2024)]{Wu2024}
J.~Wu and Z.~Jin.
\newblock Unsupervised variational translator for bridging image restoration
  and high-level vision tasks.
\newblock In \emph{European Conf. on Comp. Vision}, pages 214--231. Springer,
  2024.

\bibitem[Xue et~al.(2022)Xue, Guo, Bohn, Matzke, Viscione, Alberts, Meng, Sun,
  Zhang, Zhang, Sznitman, El~Fakhri, Rominger, Li, and Shi]{Xue2022}
S.~Xue, R.~Guo, K.P. Bohn, J.~Matzke, M.~Viscione, I.~Alberts, H.~Meng, C.~Sun,
  M.~Zhang, M.~Zhang, R.~Sznitman, G.~El~Fakhri, A.~Rominger, B.~Li, and
  K.~Shi.
\newblock A cross-scanner and cross-tracer deep learning method for the
  recovery of standard-dose imaging quality from low-dose {PET}.
\newblock \emph{European J. Nuclear Medicine and Molecular Imaging},
  49:\penalty0 1843--56, 2022.

\bibitem[Yuan et~al.(2020)Yuan, Zhou, and Qi]{Yuan2020}
N.~Yuan, J.~Zhou, and J.~Qi.
\newblock Half2{H}alf: deep neural network based {CT} image denoising without
  independent reference data.
\newblock \emph{Phy. Med. Biol.}, 65\penalty0 (21):\penalty0 215020, 2020.

\bibitem[Yue et~al.(2019)Yue, Yong, Zhao, Meng, and Zhang]{Yue2019}
Z.~Yue, H.~Yong, Q.~Zhao, D.~Meng, and L.~Zhang.
\newblock Variational denoising network: Toward blind noise modeling and
  removal.
\newblock \emph{Advances in neural info. processing systems}, 32, 2019.

\bibitem[Yue et~al.(2024)Yue, Yong, Zhao, Zhang, Meng, and Wong]{Yue2024}
Z.~Yue, H.~Yong, Q.~Zhao, L.~Zhang, D.~Meng, and K.~K. Wong.
\newblock Deep variational network toward blind image restoration.
\newblock \emph{IEEE Trans. on Pattern Analysis and Machine Intelligence},
  46\penalty0 (11):\penalty0 7011--7026, 2024.

\bibitem[Zeng et~al.(2015)Zeng, Huang, Bian, Niu, Zhang, Feng, Liang, and
  Ma]{Zeng2015}
D.~Zeng, J.~Huang, Z.~Bian, S.~Niu, H.~Zhang, Q.~Feng, Z.~Liang, and J.~Ma.
\newblock A simple low-dose {X}-ray {CT} simulation from high-dose scan.
\newblock \emph{IEEE Trans. on Nuclear Science}, 62\penalty0 (5):\penalty0
  2226–33, 2015.

\bibitem[Zhang et~al.(2018)Zhang, Isola, Efros, Shechtman, and Wang]{Zhang2018}
R.~Zhang, P.~Isola, A.~Efros, E.~Shechtman, and O.~Wang.
\newblock The unreasonable effectiveness of deep features as a perceptual
  metric.
\newblock In \emph{IEEE/CVF Conf. on Comp. Vision and Pattern Recog.}, pages
  586--95, 2018.

\bibitem[Zheng et~al.(2023)Zheng, Zhang, Ma, and Bao]{Zheng2023}
D.~Zheng, X.~Zhang, K.~Ma, and C.~Bao.
\newblock Learn from unpaired data for image restoration: A variational bayes
  approach.
\newblock \emph{IEEE Trans. on Pattern Analysis and Machine Intelligence},
  45\penalty0 (5):\penalty0 5889--5903, 2023.

\bibitem[Zou et~al.(2023)Zou, Chen, Yuan, Shen, Wang, and Fu]{Zou2023}
K.~Zou, Z.~Chen, X.~Yuan, X.~Shen, M.~Wang, and H.~Fu.
\newblock A review of uncertainty estimation and its application in medical
  imaging.
\newblock \emph{Meta-Radiology}, 1\penalty0 (1):\penalty0 100003, 2023.
\newblock ISSN 2950-1628.

\end{thebibliography}


\clearpage

\end{document}